%% file: main.tex
\documentclass[11pt]{article}
\usepackage[preprint]{acl}
\usepackage{times}
\usepackage{latexsym}
\usepackage[T1]{fontenc}
\usepackage[utf8]{inputenc}
\usepackage{microtype}
\usepackage{graphicx}
\usepackage{amsmath,amssymb,amsthm}
\usepackage{booktabs,array}
\newtheorem{proposition}{Proposition}
\newcommand{\byteguard}{\ensuremath{r_{\mathrm{b}}}}
\newcommand{\score}{\ensuremath{R}}
\newcommand{\ci}[2]{\ensuremath{[#1, #2]}}
\newcommand{\gd}{\ensuremath{\mathrm{G}{-}\mathrm{D}}}
\newcommand{\gf}{\ensuremath{\mathrm{G}{-}\mathrm{F}}}
\newcommand{\gz}{\ensuremath{\mathrm{G}{-}\mathrm{Z}}}
\newcommand{\fd}{\ensuremath{\mathrm{F}{-}\mathrm{D}}}
\newcommand{\ow}{\textsc{ow}}
\newcommand{\fw}{\textsc{fw}}
\newcommand{\utf}{\mbox{UTF-8}}
\newcommand{\fleurs}{\mbox{FLEURS}}
\newcommand{\flores}{\mbox{FLORES-200}}
\newcommand{\tabstart}{\small\setlength{\tabcolsep}{4pt}\renewcommand{\arraystretch}{1.09}}
\title{Bytes Are Not Loops:\\Detecting Repetition in Whisper by Compressing Character Patterns}
\author{Xinyi Shi}
\hypersetup{pdftitle={Bytes Are Not Loops: Detecting Repetition in Whisper by Compressing Character Patterns},pdfauthor={Xinyi Shi}}
\begin{document}
\maketitle

\begin{abstract}
The speech recognizer Whisper checks for repetition by compressing each proposed transcript. If the text shrinks enough, Whisper can discard it and try again. Swapping two equally frequent letters can reverse that decision even when every repetition stays in place. We give each distinct character a number in order of first appearance and compress the numbers. Both texts now give the same score. We also check each half to catch short loops. We tested both checks on read speech in 17 languages. In both runs we kept Whisper from feeding earlier words into later predictions. Changing the check reduced decoding attempts from 682 to 488 and mean character error rate from 30.60\% to 27.33\%. Six languages improved, eight tied and three worsened. We could predict all eight ties from a single run. In those languages the checks agreed on every attempt, even those Whisper discarded.
\end{abstract}

\section{Introduction}
\label{sec:intro}

Imagine following a talk through captions. The same sentence appears twice. Did the speaker repeat a point for emphasis, or did the captions get stuck while the speaker moved on?

Whisper turns speech into text \citep{radford2023whisper}. To catch loops like this, it checks each proposed transcript for repetition. If it mistakes a real repetition for a loop, the reader can lose words. We joined two recordings of the same advice about arriving early to get a campsite. Listeners heard it twice, but the transcript showed it only once.

Whisper compresses each proposal much as a zip file compresses a document. Repeated phrases take little space to store. If the text shrinks enough, Whisper can discard it and try again.

We ran this check on written excerpts from the same 269 passages in Tamil and English. It flagged 263 Tamil excerpts as repetitive and none in English. Could the way a computer stores letters matter even if every repetition stayed in place?

\begin{figure}[t]
\centering
\includegraphics[width=\columnwidth]{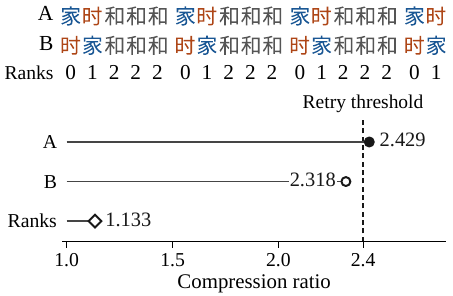}
\caption{Swapping the blue and orange symbols changes which string crosses Whisper's retry threshold. Numbering each symbol in order of first appearance gives the same ranks and score for both strings.}
\label{fig:witness}
\end{figure}

In Figure~\ref{fig:witness} the blue and orange symbols each occur four times. Swapping them leaves every repetition in place. Each symbol here takes three bytes, the units a computer uses to store text. Both strings contain the same 51 bytes in different orders.

The compressor copies repeated bytes. Look at the first three gray symbols in A. The next symbol is blue and starts with the same byte as a gray one, so the copy extends one byte further. In B the orange symbol breaks the match. A compresses to 21 bytes and B to 22. Whisper asks for another attempt when the text shrinks by a factor greater than 2.4. The ratio $51/21$ crosses that line and $51/22$ falls short.

We compress the pattern of repetition. Give the first symbol the number 0, the next new symbol 1, and so on. Reuse each number when its symbol returns. The strings now begin with $0,1,2,2,2$ and match to the end. We also check each half because ordinary words at the start can hide a loop at the end. Only the check sees the numbers.

The campsite advice now appears twice. Our check still flags 273 of 275 proposals with far more repetition than the reference transcript.

Can we tell from one run which transcripts will stay the same? We tested Whisper on 102 inputs of read speech in 17 languages. For 75 inputs the checks agreed on every attempt, even those Whisper discarded. When we switched checks and ran Whisper again, all 75 transcripts stayed the same. On the other 27 inputs our check saved attempts every time and reduced errors on 19.

Each proposal carries timestamps that tell Whisper where to resume listening. In one Tamil conversation, Whisper tried six times under either check. With the original check it resumed nearly 29 seconds into the recording. With ours it resumed just over nine seconds in.

What does a viewer gain? In 11 Thai videos we tracked 16-character passages that occur only once in the reference. Changing the check raised the share that Whisper got exactly right near the time they were spoken from 29.50\% to 35.47\%.

\section{What makes Whisper retry?}
\label{sec:mechanism}

\subsection{From a score to a new transcript}
Whisper processes up to 30 seconds of audio at a time. We call this stretch a \emph{window}. Each attempt to transcribe it produces a \emph{candidate}. Whisper builds a candidate one token at a time. A token can represent a word, part of a word, a byte or a timestamp. The timestamps tell Whisper where to start the next window. By default it can also give the next window a \emph{prompt}, a short history of the text it has already accepted.

We study two programs that process windows in order, OpenAI Whisper (\ow) and faster-whisper (\fw) \citep{openaiwhisper,fasterwhisper}. Both use \utf{}, a standard way to store characters as bytes. They pass the candidate's bytes $b$ to a compression library called zlib and compute

\begin{equation}
\byteguard(b)=\frac{|b|}{|\operatorname{zlib}(b)|}.
\label{eq:byte}
\end{equation}
The bars count bytes. For string A in Figure~\ref{fig:witness}, the ratio is $51/21=2.429$ to three decimals. This exceeds 2.4, so the check raises a \emph{flag}, a request to try again. Low confidence in the words can also prompt a retry. A decision that the audio is silent can override either request.

The programs call this retry procedure \emph{fallback}. On the first attempt, \ow{} picks the most likely token at each step and \fw{} keeps five possible continuations in play. On retries both sample tokens at random. A setting called \emph{temperature} controls this randomness. It rises from zero to 1.0 in steps of 0.2.

If all six attempts fail, \ow{} keeps the last. The \fw{} program instead prefers candidates that passed the compression check. It ranks these candidates by the confidence the model assigns to their tokens, measured by average log probability. If none passed, it ranks all six. A flag can therefore change the final text even when it causes no extra attempt.

\subsection{Why a single byte can matter}
\label{sec:bytes}

Unicode assigns a number, called a \emph{code point}, to each character, such as a consonant or a vowel sign. Several code points can form one visible unit. An English ASCII letter takes one byte in \utf{}. Most Tamil and Thai letters take three. A compressor working on bytes can exploit regularities inside these characters as well as repeated sequences of whole characters.

The compressor can copy a run of bytes it has seen before. Its format, DEFLATE, requires at least three matching bytes for a copy \citep{rfc1951,rfc1950}. It takes three English letters to reach that length, but just one Tamil letter can suffice. A copy can even end partway through a character.

That is what happens in Figure~\ref{fig:witness}. The compressor copies six bytes in both strings. In A it can keep going for one more byte of the next character. In B it must write that byte separately. The extra instruction takes the compressed length from 21 to 22 bytes. Appendix~\ref{app:witness} traces both strings through the compressor and the two programs.

\subsection{Does this occur beyond the example?}
\label{sec:evidence}

\paragraph{Changing the alphabet.}
We take 167 windows of English reference text and replace each distinct non-space character with a new symbol (Appendix~\ref{app:census}). The byte check flags none of the original windows. It flags 99\% when the replacements come from a compact block of Chinese characters, and 63\% when they span several blocks. The intervention preserves the pattern of repeats. The next test also holds the number of occurrences of each byte fixed.

\paragraph{Holding the byte distribution fixed.}
We apply a stricter test to first attempts from the GPU evaluation in Section~\ref{sec:setup}. Within a candidate we exchange only letters with equal frequencies, \utf{} widths, scripts and Unicode categories. We keep other positions fixed. Both character and byte frequencies are preserved. We compare eight fixed permutations per candidate after normalization. The byte decision changes at least once on 47 of 6,349 candidates with the prompt enabled and 31 of 6,152 with it disabled. Our check changes on none. Appendix~\ref{app:witness} gives the protocol.

\paragraph{Unmodified text.}
We also test parallel references from \flores{} \citep{nllb2022}. We group sentences until the English text reaches 70 words and use the corresponding 269 groups in each of 204 language and script combinations. On the full text the byte check flags 0\% of Tamasheq groups in Latin script and 99\% in Tifinagh.

A single attempt usually fits less text. We cap each group at 224 Whisper tokens, decode the prefix and trim outer whitespace. The byte test flags 683 of 54,876 prefixes, including 263 of 269 in Tamil, 156 in Thai and none in English.

\section{A check based on repeated symbols}
\label{sec:method}

\subsection{Number characters as they appear}
Return to Figure~\ref{fig:witness}. After the first two symbols, the third appears three times, giving $0,1,2,2,2$ in both strings. Each numbered string takes 17 bytes and compresses to 15. Both pass with a ratio of 1.13. Universal compression calls this sequence a \emph{pattern} \citep{orlitsky2004patterns}.

A letter and its accent can be stored together or separately. We put equivalent spellings into a common form using Unicode normalization (NFC) and trim surrounding whitespace. Call the result $y$. We number its distinct code points in order of first appearance and call each number a \emph{rank}. We store one byte per rank to form $\beta(y)$. Its length divided by its compressed length under zlib gives $r(y)$. An empty block scores zero. If a block has more than 256 distinct code points, its ranks no longer fit in one byte each, so we omit that score.

\paragraph{Why test the halves?}
A short loop at the end of a window can be diluted by ordinary speech at the start. For $n=|y|$ code points and $h=\lfloor n/2\rfloor$, our statistic is
\begin{equation}
\score(y)=\max\{r(y),r(y_{1:h}),r(y_{h+1:n})\}.
\label{eq:score}
\end{equation}
We split only the text. We normalize, trim and number each block afresh. If no score is available, the check stays silent. In Figure~\ref{fig:witness} the halves have eight and nine symbols. Both strings still pass. We keep Whisper's rule of flagging scores above 2.4 (Appendix~\ref{app:threshold}).

\subsection{Assumptions and predictions}
\label{sec:paths}
\paragraph{When does renaming leave the check unchanged?}
The swap in Figure~\ref{fig:witness} preserves which positions match. This is all the numbering needs.

\begin{proposition}
\label{prop:inv}
Fix the compressor and its settings. Suppose two texts give corresponding blocks of the same length after preprocessing. If every pair of positions holds equal code points in one block exactly when it does in the other, the checks agree.
\end{proposition}
\begin{proof}
New symbols occur at the same positions, and each repeated symbol points back to the same first occurrence. Both blocks therefore have identical ranks. Either both exceed the alphabet limit or both send identical bytes to the compressor.
\end{proof}

The condition applies after preprocessing. Renaming a letter can let it combine with a nearby accent during NFC. Renaming a space can change what gets trimmed.

On the 54,876 reference prefixes, our check flags ten. Only two also trigger the byte check. Raising the byte cutoff can remove flags, but it can never create the eight new ones (Appendix~\ref{app:threshold}).

\paragraph{When does the transcript stay the same?}
Compare both flags on every attempt of one run, including those Whisper discards. If the flags always agree, can we predict the other run?

\begin{proposition}
\label{prop:path}
Fix all decoder settings except the check. From identical states, assume identical candidate generation, including confidence scores and updates to the random state. If the decoder uses compression only through its flag, agreement of the two flags on every attempt of one run implies identical paths from a shared initial state.
\end{proposition}
\begin{proof}
The first candidate is the same. Equal flags give the same retry decision and the same candidates to choose from. Both runs keep the same text and advance to the same time with the same prompt and random state. The argument repeats at each step.
\end{proof}

A disagreement need not change the transcript. For example, low confidence can already force a retry, so both programs ask for a new candidate.

\clearpage
\section{Comparing the checks on speech}
\label{sec:setup}

\paragraph{What should we compare?}
Table~\ref{tab:main} separates two choices. In \emph{Default}, Whisper compresses the original bytes and passes earlier words to the next window as a prompt. In \emph{Bytes}, we turn off the prompt. In \emph{Pattern}, we keep it off and switch to our check. Comparing Bytes with Pattern isolates the effect of the check. The model, cutoff and rules for silence and low confidence stay fixed within each row. Section~\ref{sec:prompt} compares the checks with the prompt on.

\paragraph{Recordings.}
We use \fleurs{}, a collection of people reading sentences aloud \citep{conneau2023fleurs}. We selected ten languages in which the byte check often flags \emph{full} reference passages, and seven control languages. We keep all 17 in every main comparison. Appendix~\ref{app:panel} describes the selection.

We join short recordings so that decisions can affect later windows. In the clean condition we add 0.3\,s of silence after each file. In the stress condition we also insert ten seconds after every third file, alternating silence and low-level noise. The two conditions have the same speech and reference words. A longer pause can help recognition if it moves a window boundary.

\paragraph{Two tests on different recordings.}
To trace individual decisions, we run \fw{} Turbo on a central processing unit (CPU) with eight-bit weights. Each language contributes three recordings, each made from six files. This gives 51 recordings and 102 inputs across the two conditions. We specify the language, set the random seed to zero and load a fresh model for each run.

To see whether the effect persists across models and programs, we also run both checks on a graphics processing unit (GPU). For each language we join 30 other held-out files into one recording. We run Turbo in both programs and large-v3 in \ow{}. We repeat each comparison with three random seeds. Across the three setups this gives 306 matched runs per check. Appendix~\ref{app:panel} gives the sampling and measurement order.

\paragraph{Measuring errors.}
Character error rate (CER) is the minimum number of insertions, deletions and replacements needed to turn a reference into a transcript, divided by the reference length. Word error rate counts edits to words instead. We normalize both texts before scoring (Appendix~\ref{app:scoring}).

We average CER within each language and then give each language equal weight. For the intervals in Table~\ref{tab:main} we sample 17 languages with replacement 10,000 times, keeping the results for each language together. We report the middle 95\% of the paired differences \citep{bisani2004bootstrap}.

\begin{table*}[t]
\centering
\tabstart
\begin{tabular}{@{}lrrrrr@{}}
\toprule
 & \multicolumn{3}{c}{Mean character error rate (\%)} & \multicolumn{2}{c}{Reduction in points and 95\% interval}\\
\cmidrule(lr){2-4}\cmidrule(l){5-6}
Setup & Default & Bytes & Pattern & Default $-$ Pattern & Bytes $-$ Pattern\\
\midrule
CPU, \fw{} Turbo & 34.50 & 30.60 & 27.33 & $7.16$ \ci{2.54}{12.53} & $3.27$ \ci{-0.12}{8.60}\\
\midrule
GPU, \ow{} Turbo & 31.09 & 30.37 & 27.02 & $4.07$ \ci{0.29}{9.26} & $3.35$ \ci{-0.11}{8.52}\\
GPU, \fw{} Turbo & 29.96 & 30.11 & 27.66 & $2.30$ \ci{-0.65}{6.50} & $2.45$ \ci{-0.07}{6.84}\\
GPU, \ow{} large-v3 & 39.48 & 28.10 & 25.02 & $14.46$ \ci{9.40}{20.48} & $3.09$ \ci{0.13}{7.65}\\
\bottomrule
\end{tabular}
\caption{Only Default uses previous text. The last column isolates the check. All four means favor Pattern, but only the large-v3 interval in that column excludes zero. Differences use unrounded rates.}
\label{tab:main}
\end{table*}

\section{Which retries matter?}
\label{sec:results}

\subsection{Where the improvement comes from}

Table~\ref{tab:main} shows why it matters which comparison we make. On the 102 CPU inputs, the pattern check reduces mean CER by 7.16 points relative to the default. With the prompt held off, changing the check accounts for 3.27 points. The paired interval for this difference runs from a 0.12-point loss to an 8.60-point gain.

Turning off the prompt has very different effects across the GPU setups. It accounts for 11.37 of the 14.46 points gained with \ow{} large-v3, but raises CER slightly with \fw{} Turbo. Changing the check with the prompt off reduces mean CER by 2.45 to 3.35 points across these setups. Our prespecified test required a gain over the default with an interval entirely above zero in all three. The \fw{} Turbo interval crosses zero, so the joint test fails.

\begin{figure*}[t]
\centering
\includegraphics[width=\textwidth]{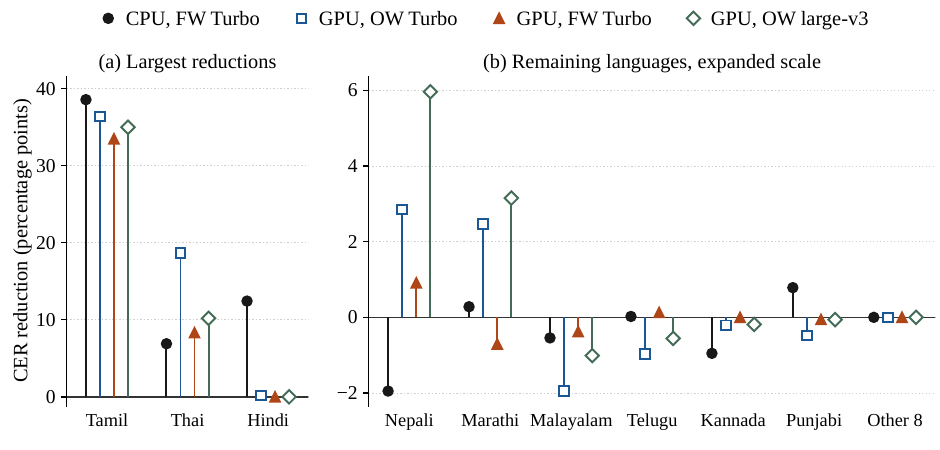}
\caption{Reduction in character error rate from replacing Bytes with Pattern, with the prompt off. Positive values favor Pattern. Panel (a) shows the three languages with a gain above ten points in at least one setup. Panel (b) uses a finer scale. Bengali and all seven controls tie in every setup (Table~\ref{tab:perlang}).}
\label{fig:languages}
\end{figure*}

\paragraph{Why the typical language hardly moves.}
Against the default, our setting improves recognition in 14 languages and worsens it in three on the CPU recordings. With the prompt off on both sides, six languages improve, eight tie and three worsen (Figure~\ref{fig:languages}). In all eight ties, including all seven controls, the checks agree on every attempt. With the prompt off, every setup has a median change of zero.

Where should we expect the largest gains? In clean Tamil speech, the byte check flags 17 of 19 first attempts by \ow{} Turbo at seed zero. The pattern check spares all 17. In Hindi it spares one in 24. Across 17 languages and three GPU setups, the fraction of first attempts spared and the reduction in clean CER averaged over seeds have a rank correlation of 0.54. It falls to 0.22 without Tamil and Thai.

We examined all 51 recordings after scoring both conditions (102 CPU inputs). The three Tamil recordings account for 69.4\% of the net gain over the byte check. Adding one Hindi and one Thai recording brings the share to 104.2\%. On the other 46, mean CER rises by 0.15 points.

\subsection{Which candidates does the check spare?}
\label{sec:spare}

If the pattern check simply lets everything pass, it will save work but miss the loops Whisper needs to catch. We compare the checks on exactly the same 7,141 candidates from ten languages, including speech with genuine repetitions. Each candidate contains at least 32 characters after normalization and removal of spaces.

First we find the closest passage in the reference transcript and divide its edit distance by the candidate length. Then we slide a 16-character window over the candidate. Each time a sequence occurs more often than it does in the reference, we count the extra copy. Dividing by the number of window positions gives the fraction of excess copies (Appendix~\ref{app:halves}).

\begin{table}[t]
\centering\tabstart
\begin{tabular}{@{}lrrr@{}}
\toprule
Candidate group & Count & Bytes & Pattern\\
\midrule
Distance $\leq 5\%$ & 283 & 96 & 0\\
Distance $\geq 50\%$ & 757 & 360 & 329\\
\midrule
No excess copies & 6,238 & 1,038 & 0\\
Excess $(0,50\%]$ & 628 & 556 & 75\\
Excess $>50\%$ & 275 & 275 & 273\\
\bottomrule
\end{tabular}
\caption{How many candidates does each check flag? The first two rows show opposite ends of the distance scale. The last three partition the same 7,141 candidates by excess repetition.}
\label{tab:spare}
\end{table}

Table~\ref{tab:spare} shows that the byte check flags 96 of the 283 candidates close to a reference passage. Our check spares all 96. At the other extreme, it still flags 273 of 275 candidates with extensive repetition. The largest change is in the middle group, where flags fall from 556 to 75. The 481 spared candidates include 42 close to the reference and 26 at least 50\% away.

\paragraph{Why look at the halves?}
Checking just the entire numbered string catches 265 of the 275 heavily repetitive candidates. Looking at the halves recovers eight more. In 26 of the 306 GPU runs this leads to a different sequence of attempts. At the first changed window, all 26 have fewer excess copies. Over the entire recording, 16 have fewer errors and ten have more. The mean CER change stays within 0.13 points in each setup (Appendix~\ref{app:halves}).

\subsection{From a candidate to a recording}
\label{sec:prediction}

We recorded all 488 attempts from the CPU run with the pattern check and applied the byte check to the same text. On 75 of 102 inputs the checks always agreed. These inputs include every recording in eight languages. Proposition~\ref{prop:path} predicts that all 75 transcripts will stay the same. Decoding with the byte check confirmed all 75 predictions, down to the sequence of attempts and segments.

On the remaining 27 inputs the first difference always came when the pattern check spared a candidate that the byte check flagged. All 27 took fewer attempts. Character errors fell on 19, rose on seven and stayed the same on one.

\paragraph{Does Whisper skip speech when it tries fewer times?}
The mean deletion rate falls by 2.51 points, yet on five inputs it rises under every optimal alignment. Listening also reveals a problem with using deletions as a proxy for missed speech. In Kannada, the two transcripts agree until the speech ends. The pattern check then accepts a much longer passage over noise. This adds 67 errors, yet the extra text reduces the number of deletions counted by at least 77 (Appendix~\ref{app:tails}).

\subsection{Why keep a repetition check at all?}
\label{sec:disable}
We disabled compression checks while keeping the prompt off and the low-confidence rule in place. On the same 102 inputs, this reduces attempts from 488 to 436 but raises mean CER from 27.33\% to 28.78\%. The increase is 1.45 points with a 95\% interval of 0.11 to 3.20 points. On a Mandarin recording, for example, the pattern check prevents 188 insertions. All 87 inputs on which it raises no flag give identical paths with the check removed (Appendix~\ref{app:direct}).

\section{When would a user switch?}
\label{sec:deployment}

\subsection{What if Whisper uses previous text?}
\label{sec:prompt}
A user who keeps the default prompt can replace just the check. On the CPU recordings this cuts attempts from 800 to 624 and lowers mean CER from 34.50\% to 32.83\%. Six languages improve, six tie and five worsen. The interval for the 1.66-point reduction spans a 2.12-point loss to a 6.33-point gain. Without Tamil the pattern check trails by 0.17 points.

Two losses occur even though Whisper generates exactly the same candidates. At the end of an English recording, the pattern check flags the only candidate the byte check would have spared. With no unflagged option left, \fw{} reconsiders all six attempts and selects a passage with eleven full copies of one sentence. The number of errors rises from 135 to 824 (Appendix~\ref{app:empty}).

\subsection{Could we just tune the byte cutoff?}
In one Kannada recording the pattern check flags a candidate with a byte score of 3.2368 and passes another scoring 3.6190. Any byte cutoff that catches the former must catch the latter. Even so, a single tuned cutoff can reproduce all but six of the 488 decisions on the fixed CPU candidates.

We also run Whisper with byte cutoffs tuned for each language and with phrase rules adapted from SGLang-Omni and CrisperWhisper. All nine differences from the pattern check in mean CER are smaller than 0.33 points in magnitude. The pattern check requires no calibration texts for individual languages (Appendix~\ref{app:alternatives}).

\subsection{What does the listener gain?}

\paragraph{When the speaker really does repeat.}
The campsite example in the introduction comes from a test in eight languages. We join two or three readings of each sentence, using a different recording each time. With \ow{} Turbo at seed one, the byte check keeps the campsite advice once and the pattern check twice. For a sentence about the governor of California, the counts reverse.

Across the three GPU setups, the pattern check increases the share of readings with at least half their characters matched. The gain exceeds seven points even under the least favorable alignment of the original scripts. Getting the exact number of verbatim copies remains hard. The byte check succeeds in 554 of 2,592 comparisons and the pattern check in 555 (Appendix~\ref{app:repeat}).

\paragraph{Conversations and video.}
We chose two languages with large gains on read speech. We used 93 Tamil conversation files from 64 sources \citep{mehendale2026indic} and restored the timing between adjacent Thai excerpts to obtain 59 continuous stretches from 11 videos \citep{sirichotedumrong2026typhoon}. Each source has equal weight within its language. We keep the prompt off for both checks.

In Thai, changing the check reduces mean CER from 28.66\% to 20.55\%. Nine videos improve and two tie. In Tamil, all 64 sources improve and mean CER falls from 84.82\% to 64.41\%. Why is the larger gain harder to interpret?

We looked for phrases that Whisper transcribed at the right time. We took sequences of 16 characters that occur just once in the reference and searched for an exact match near the time each was spoken. In Thai the share recovered rises from 29.50\% to 35.47\%. In Tamil it rises from 0.04\% to just 0.61\%. The Tamil word error rate is still 94.56\%.

To see how much the character score rewards the right letters in the wrong order, we shuffled each transcript eight times, keeping letters with their combining marks. The Thai advantage disappears. In Tamil, 10.33 of the 20.41 points remain on average. Whisper writes more letters in the right script, but that alone gives little assurance that a listener will get the right words (Appendix~\ref{app:transfer}).

\begin{table*}[t]
\centering
\tabstart
\begin{tabular}{@{}llrrrrrr@{}}
\toprule
 & & \multicolumn{3}{c}{Transcription time (s)} & \multicolumn{3}{c}{Peak memory (MiB)}\\
\cmidrule(lr){3-5}\cmidrule(l){6-8}
Device & Library and precision & Default & Bytes & Pattern & Default & Bytes & Pattern\\
\midrule
CPU & \fw{} int8 & 2,571.72 & 2,309.27 & 1,560.40 & 2,174 & 2,195 & 2,098\\
CPU & \ow{} fp32 & 5,464.60 & 4,036.73 & 2,146.24 & 4,950 & 4,946 & 4,947\\
T4 & \fw{} float16 & 55.16 & 46.90 & 29.43 & 2,486 & 2,454 & 2,422\\
T4 & \ow{} fp16 decoding & 122.20 & 107.81 & 54.51 & 5,624 & 5,490 & 5,490\\
\bottomrule
\end{tabular}
\caption{Time and peak memory on three selected clean recordings (Tamil, Bengali and English, 284.56\,s combined). We decode each twice in opposite orders after warm-up. Each row compares the same three settings as Table~\ref{tab:main}. We sum time over six calls and take the largest process memory on CPU or sampled device use on T4.}
\label{tab:cost}
\end{table*}

\subsection{When do fewer retries save time?}

\paragraph{Where Whisper resumes listening.}
Return to the Tamil conversation in the introduction. Only the sixth attempt passes the byte check. The pattern check also admits the fifth, which wins. Its timestamp advances the recognizer only 9.44 seconds instead of 28.86. Over the full conversation, Whisper opens 112 windows instead of 66. It tries fewer times per window but makes 578 attempts instead of 386.

Across all the Tamil conversations, attempts rise from 8,243 to 8,816 when we replace the byte check. In the Thai videos they fall from 1,316 to 381.

\paragraph{If we know where each sentence ends.}
Even the benefit on read speech depends on how the audio is divided. On a subset of 204 short files, the default and our setting yield 36.74\% and 27.62\% CER when files are joined. With each file submitted separately, they yield 18.72\% and 17.87\% (Appendix~\ref{app:capacity}).

\paragraph{Time and memory.}
The pattern check needs no training or new weights. It numbers the text Whisper has already produced and runs up to three compressions per attempt. On the 102 CPU inputs the default takes 800 attempts. Without the prompt the byte check takes 682 and the pattern check takes 488.

We time both programs on the same three readings, one call at a time (Table~\ref{tab:cost}). The pattern setting cuts transcription time by 39--61\% against the default and 32--49\% against the byte check without a prompt. Almost all the latter savings come from Tamil, the only one of the three recordings where the two checks change the transcript. Peak memory is similar. One T4 call uses 32\,MiB more than the default (Appendix~\ref{app:cost}).

On the timed English file, \ow{} on CPU makes 46 errors with the default, including eight deletions. With the prompt off, both checks yield 152 errors including 144 deletions. Here, disabling the prompt saves time but leaves out speech.

\section{Related work}
\label{sec:related}
Translations can differ widely in token count \citep{petrov2023tokenizer,ahia2023languages}. Parity-aware tokenization aims to narrow that gap \citep{foroutan2026parity}. \citet{taguchi-chiang-2024-language} showed that the choice of script affects how accurately a model learns to transcribe speech. We isolate an effect that arises after the model has produced a transcript. Swapping two letters can reverse a retry decision while preserving every repetition and the frequency of every byte.

Text generators can learn to avoid repetition \citep{welleck2020unlikelihood,xu2022learning}. The LZ penalty uses compression to discourage repetitive continuations during decoding \citep{ginart2026lz}. In verbatim speech recognition, a repetition can be exactly what the speaker said \citep{wagner2024crisperwhisper}. This is why we test both spurious loops and recordings in which a sentence really occurs twice.

Whisper can invent words during pauses \citep{koenecke2024careless}, and aggregate error rates can obscure these failures \citep{atwany2025lost}. WhisperX uses speech boundaries to reduce loops \citep{bain2023whisperx}. \citet{kumar2026overcoming} feed intermediate predictions back into the decoder. Whisper-CD compares predictions on clean and perturbed audio \citep{whispercd2026}.

SGLang-Omni looks for repeated character sequences and CrisperWhisper for repeated token sequences \citep{sglangomni,crisperloop}. We borrow the idea of a pattern from universal compression \citep{orlitsky2004patterns}. Numbering symbols lets us ignore their identities and keep Whisper's threshold across languages without retraining or calibration text. By comparing the byte and pattern checks on all attempts of a single run, we can identify recordings where switching checks will preserve every word (Proposition~\ref{prop:path}).

\section{Conclusion}
Whisper can retry a transcript because of how its letters are stored. Numbering characters in order of first appearance makes the two strings in Figure~\ref{fig:witness} indistinguishable to the compressor. Looking at each half also catches loops hidden in longer passages.

Agreement on every attempt let us predict which transcripts would stay the same. A disagreement can change more than the words in front of the recognizer. In the Thai videos, Whisper recovers more phrases at the right time with fewer attempts. In the Tamil conversation, the words it keeps determine where it listens next.

\section*{Limitations}
\paragraph{What the text tells us.}
A candidate can match a passage spoken much earlier in the recording. Both careful transcriptions and errors occur among candidates that the pattern check spares. Listening uncovered both real repetitions and spurious loops. The selected clips cannot give their population frequencies.

\paragraph{Which recordings benefit.}
We selected languages and joined short recordings to expose how a sequential decoder behaves when the language is known. Both main panels use the same corpus, and translated prompts recur. Neither hardware nor recordings vary in isolation across panels. The additional Tamil and Thai sources test two languages with large effects in read speech. The paired intervals describe sensitivity to the units sampled in each experiment.

The prompt and no-check controls reuse the same read speech. The two continuous-speech collections differ in speakers, recording conditions and annotation. These differences limit what we can attribute to language alone.

\paragraph{Which decisions transfer.}
The symbol swaps test sensitivity to encoding even when the resulting text is implausible. A code point can be smaller than the unit a reader sees. Canonical numbering preserves the repetition of code points within a block and discards their identity. Different scripts can still express the same content with different repetition patterns. Compression depends on the library and the amount of text available. Short or approximate loops can escape detection. We do not address the underlying quality of the acoustic model.

Our replacement changes the meaning of the reported compression score. Downstream filters that read this value require a separate check. Batched decoders, streaming services and other implementations may use different selection rules. CER does not measure the severity of a wrong word or whether a pause contains speech.

\section*{Ethical Considerations}
We use existing speech and text collections under their respective terms (Appendix~\ref{app:data}). We report aggregates and discuss selected excerpts. We do not redistribute audio. In sensitive uses such as captioning a consultation, missing speech can matter as much as invented speech. A lower average error rate provides insufficient assurance for unattended use.

\section*{Acknowledgments}
OpenAI Codex, Claude and Gemini assisted with code, analysis, review and drafting. Gemini also assisted with exploratory checks of selected public speech excerpts. We kept the listening checks separate from the scored comparisons. None of those judgments served as human labels, changed the references or determined the choice of method.

\bibliography{refs}
\clearpage
\appendix
\input{appendix}
\end{document}

%% file: appendix.tex
\section{From a byte to a retry}
\label{app:witness}

\paragraph{Reading the supplementary tables.}
The supplementary tables use the codes in Table~\ref{tab:arms}. Default, Bytes and Pattern correspond to D, F and G. Table~\ref{tab:perlang} gives reductions as in the main text. Elsewhere we report signed differences in error rates, so a negative $\gf$ means a positive reduction from Bytes in Table~\ref{tab:main}.

\begin{table}[t]
\centering\tabstart
\begin{tabular}{@{}clll@{}}
\toprule
 & Previous text & Unit & Text tested \\
\midrule
D & On  & \utf{} byte & Whole \\
F & Off & \utf{} byte & Whole \\
Z & Off & Rank & Whole \\
G & Off & Rank & Whole and halves \\
H & On  & Rank & Whole and halves \\
N & Off & --- & None \\
\bottomrule
\end{tabular}
\caption{Rank denotes the first-occurrence code of a Unicode code point. N retains low-confidence retries.}
\label{tab:arms}
\end{table}

\subsection{An example with fixed frequencies}
The two strings in Figure~\ref{fig:witness} have the same sequence of ranks,
\[
\mathtt{01222012220122201}.
\]
In A, the symbols for ranks $0,1,2$ are U+5BB6, U+65F6 and U+548C. In B, the first two exchange roles. The three encodings in hexadecimal are \texttt{E5 AE B6}, \texttt{E6 97 B6} and \texttt{E5 92 8C}. Both texts contain four occurrences of each of the first two symbols and nine of the third. We found this example by searching for a swap that changes the decision.

DEFLATE allows a copy of 3 to 258 bytes from up to 32,768 bytes back \citep{rfc1951}. For characters of fixed width $w$ bytes, $\lceil3/w\rceil$ consecutive characters reach the minimum length. The compressor chooses which matches to encode. For zlib 1.3 at its default compression level, each stream contains one DEFLATE block with fixed Huffman codes. The first nine input bytes use 80 bits. Starting at offset 9, a distance-three copy writes two more instances of U+548C. The next byte is \texttt{E5} in A, which extends the same copy, and \texttt{E6} in B, which requires a literal. The copy uses 12 bits either way. From offset 16, both encoders copy 35 bytes at distance 15, using 17 bits. Table~\ref{tab:bits} gives the complete accounting.

\begin{table}[t]
\centering\tabstart
\begin{tabular}{@{}lrr@{}}
\toprule
Operation & A & B\\
\midrule
Block header (bits) & 3 & 3\\
Initial literals & 80 & 80\\
First copy & 12 & 12\\
Additional literal & 0 & 9\\
Second copy & 17 & 17\\
End of block & 7 & 7\\
\midrule
Total before padding (bits) & 119 & 128\\
After padding (bytes) & 15 & 16\\
With wrapper (bytes) & 21 & 22\\
\midrule
$\byteguard$ & 2.429 & 2.318\\
$\score$ & 1.133 & 1.133\\
\bottomrule
\end{tabular}
\caption{The zlib wrapper adds two header bytes and four checksum bytes. The decision tests $5|b|>12|\operatorname{zlib}(b)|$ strictly. Other conforming encoders can make different choices.}
\label{tab:bits}
\end{table}

\subsection{Following the program branches}
We pass these strings through the installed programs, substituting a fixed generator for model predictions. The first call produces A or B. If requested, a second call returns a short non-repeating text. We allow temperatures 0 and 0.2. With average log probability $-0.2$ and silence probability zero, both sequential programs retry A alone under F and neither string under G. With the same one-window inputs, D behaves like F in \ow.

With average log probability $-2$, \ow{} retries both strings under all three configurations. Setting the silence probability to 0.9 as well leads it to skip both. In the \fw{} batched forward path, changing this statistic alters the reported score but does not cause a retry. The 18 \ow{} and eight \fw{} branch checks manipulate candidate values directly. No speech-recognition accuracy is inferred from them.

\subsection{Permutations of model output}
For each first attempt in the GPU runs of D and F, we apply NFC and strip outer whitespace. We group characters by frequency, script, Unicode general category and \utf{} width. Only letters with combining class zero are eligible. The scripts considered are Arabic, Bengali, Cyrillic, Devanagari, Gurmukhi, Han, Hangul, Hiragana, Kannada, Katakana, Latin, Malayalam, Tamil, Telugu and Thai.

Within each group, match the sorted list of code points to a permutation of itself. For order $i$ from 0 through 7, sort the second list by the SHA-256 digest of the ASCII prefix \texttt{wg-matched-v1/}, one byte $i$, a slash and the \utf{} character, breaking ties by code point. If the result would violate NFC, retain the original without redrawing. This happens in 28 D and 12 F transformations. We retain empty strings and cases in which no permutation changes the text. Scoring both strings after the same normalization isolates the effect of the exchange. Native byte checking need not normalize first.

\begin{table}[t]
\centering\tabstart
\begin{tabular}{@{}lrrrr@{}}
\toprule
Sample & Count & Size & New & Lost\\
\midrule
D & 6,349 & 3,966 & 19 & 28\\
F & 6,152 & 3,831 & 16 & 15\\
D, distinct & 3,079 & 1,871 & 19 & 19\\
F, distinct & 2,377 & 1,459 & 13 & 11\\
\bottomrule
\end{tabular}
\caption{First attempts for which at least one permutation changes the compressed size, adds a byte flag or removes one. Distinct rows count a normalized string once per configuration.}
\label{tab:match}
\end{table}

Every order changes some byte decisions. Across 100,008 comparisons, 185 D and 98 F decisions flip. A single input can contribute up to eight such events. Table~\ref{tab:match} counts inputs instead. The check based on ranks never flips. The paired tests used Unicode 15.1.0, the \texttt{regex} package version 2025.11.3 and zlib 1.3.

\paragraph{Boundary of the invariance result.}
Suppose a text contains the letter x, a combining acute accent and the letter a. Exchanging x and a permits the first letter and accent to compose into one code point. Even an injective exchange on the original alphabet can therefore move the split after NFC. For the same reason, an implementation that splits before normalization need not return the same score. If the whole block has 257 distinct code points, a half may still be eligible. For example, 200 copies of one symbol followed by 256 other distinct symbols leave a compressible first half.

\paragraph{Reference implementation.}
The following code consumes a decoded Unicode string. It returns a score, with zero as the inactive value when no block fits. Time and auxiliary space are linear in the candidate length for a fixed-size compressor window and a fixed character set, assuming constant-time lookup and linear normalization. There is no trained component.

\begin{small}
\begin{verbatim}
import unicodedata as ud
import zlib

def clean(s):
    s = ud.normalize("NFC", s)
    return s.strip()

def rank_ratio(s):
    ids = {}
    buf = bytearray()
    for c in clean(s):
        k = ids.setdefault(c, len(ids))
        if k >= 256:
            return None
        buf.append(k)
    data = zlib.compress(buf)
    return len(buf) / len(data)

def score(s):
    y = clean(s)
    h = len(y) // 2
    v = [rank_ratio(t)
         for t in (y, y[:h], y[h:])]
    ok = [r for r in v if r is not None]
    return max(ok, default=0.0)
\end{verbatim}
\end{small}
The comparison is \texttt{score(s) > 2.4}. The added check operates on text already decoded by the library. It can be integrated directly into the fallback routine. Our experiments substitute the score at the library call site. A process-wide substitution can also affect other callers of the same module.

\section{Text experiments}
\label{app:census}

\subsection{Changing the alphabet of English}
For the English relabeling experiment, we traverse test and then development references from \fleurs{}, skipping duplicate raw transcripts. We concatenate until the duration from the file metadata reaches 24 seconds, then start a new group. We keep 167 complete groups. We replace all 94 distinct non-whitespace code points, including punctuation. Whitespace stays in place.

For the $i$th code point in sorted order, counting from zero, the four substitutions use base U+0410 plus $i$, U+4E00 plus $i$, U+3400 plus $280i$, and U+20000 plus $i$. These are synthetic alphabets. For the same code-point pattern and width, the spacing of the assigned values affects how many leading bytes are shared.

\begin{table}[t]
\centering\tabstart
\begin{tabular}{@{}lrrrr@{}}
\toprule
Alphabet & Bytes & IDs & Entropy & G\\
\midrule
Original & 0 & 0 & 0 & 0\\
Cyrillic & 1 & 167 & 0 & 0\\
CJK, contiguous & 166 & 167 & 65 & 0\\
CJK, spaced & 105 & 167 & 2 & 0\\
CJK, four bytes & 167 & 167 & 167 & 0\\
\bottomrule
\end{tabular}
\caption{Counts out of 167 English reference groups. Each rule sees the complete string or its retokenization. IDs uses the two-byte option and entropy uses the final 32 text tokens.}
\label{tab:alphabet}
\end{table}

As a sensitivity check we draw five random injective maps from each of several blocks, requiring NFC-stable letters. With three-byte CJK symbols, the byte test flags 76 to 90 windows, compared with 166 for the contiguous assignment in Table~\ref{tab:alphabet}. The corresponding ranges for Hangul syllables, extended Cyrillic and four-byte CJK are 88--106, 0--0 and 167--167. The rank scores agree exactly with the originals throughout.

\subsection{A census at fixed token budgets}
Grouping the 1,012 parallel devtest rows of \flores{} by English word count yields 269 complete passages. Sentence separators are spaces except for the Chinese, Japanese, Thai, Khmer, Lao, Myanmar and Tibetan script codes in the grouping program. We prepend a space for tokenization and use the multilingual Whisper tokenizer with 100 language tokens.

Table~\ref{tab:census} compares four checks found in Whisper implementations \citep{wolf2020transformers,whispercpp,orhon2025whisperkit,openaiwhisper,fasterwhisper}. Each is an isolated rule applied to references at a specified budget. The table does not simulate confidence, silence, temperature selection or the frequency of any configuration in production.

\begin{table}[t]
\centering\tabstart
\begin{tabular}{@{}lrrr@{}}
\toprule
Check & Cap & $\geq$10\% & $\geq$50\%\\
\midrule
\utf{} ratio $>2.4$ & 224 & 3 & 2\\
Two-byte IDs $>1.35$ & 444 & 60 & 50\\
Four-byte IDs $>2.4$ & 224 & 50 & 40\\
Entropy $<2.4$ & 224 & 22 & 19\\
Rank and halves $>2.4$ & 224 & 0 & 0\\
\bottomrule
\end{tabular}
\caption{Number of language and script combinations out of 204 where the indicated fraction of 269 reference groups raises a flag. The Transformers two-byte option is off by default.}
\label{tab:census}
\end{table}

\paragraph{Bytes.}
For \ow{} and \fw{}, decode the first 224 tokens and trim both ends. This approximates text capacity with no intervening timestamps. In \fw{} the actual bound also depends on prompt length. Of 54,876 prefixes, 5,524 truncated strings end in the replacement character U+FFFD. A cut can split a multibyte character.

On complete groups, 33 language and script combinations reach at least 50\% flags. Kashmiri written in Arabic and Devanagari scripts gives 0\% and 74\%, respectively. After truncation only Tamil and Thai still reach 50\%. English gives zero under all the checks in Table~\ref{tab:census}.

\paragraph{Token identifiers.}
For the optional Transformers check, serialize each token ID in two little-endian bytes and use a content budget of 444, reserving four prompt positions out of 448. The WhisperKit calculation uses four little-endian bytes per token at a 224-token cap. The ratio in each case divides the serialized byte count by the compressed byte count.

\paragraph{Tail entropy.}
For a proxy of the whisper.cpp test, assign synthetic start and end timestamps to each sentence in proportion to its character length within a 30-second group. Interleave these tokens with each sentence's text tokens. For sequences longer than 32 after truncation, compute $-\sum_j p_j\log p_j$ for empirical token proportions in the last 32 positions, using natural logs. Real timestamps can differ.

At least one of the first four checks flags a majority of windows in 51 combinations. Omitting the optional two-byte rule leaves 41. The set includes languages without a corresponding Whisper language token. This census establishes variation in rule behavior even on reference text. It cannot establish how many speakers experience a retry.

\subsection{Preprocessing and overlap}
Keeping outer whitespace on truncated inputs gives 688 byte flags. Trimming removes 20 and creates 15, yielding 683. The number of combinations at or above 10\% falls from four to three. Reversing the order of normalization and splitting changes 18 scores across the full and capped checks and no decisions at 2.4.

On the matched prefixes we also apply the two phrase tests described in Appendix~\ref{app:alternatives}. The character test flags three inputs, the token test 11 and G ten. Each intersects the 683 byte flags in just two inputs. The union of the four sets contains 701 inputs. Similar totals can conceal almost disjoint decisions.

\section{Speech and estimation}
\label{app:panel}

\subsection{Construction and selection}
The panel contains ten languages selected from those with high byte flag rates on \emph{complete} reference groups and seven controls. Only two of the ten meet the majority criterion after the cap in Table~\ref{tab:census}. Membership in the control group does not guarantee that a recognizer never repeats in that language.

\paragraph{GPU recordings.}
Within each language, read the \fleurs{} test audio archive in its stored order. Link each file to the raw transcript in the third column of the annotation and keep the first occurrence of each distinct transcript. For the GPU evaluation, skip the first 90 distinct transcripts and exclude sentences used in the test-split repetition sets. Take the next 30 eligible files. Other recordings informed the design of the rule and the choice to keep the halves.

\paragraph{Development screen.}
We test a narrower selection rule. It requires byte flags on at least half the full groups and greedy decoding CER below 50\% on development speech. Each model transcribed 30 distinct development files per language through \ow{} individually, with the prompt and fallback off. One file can still span several decoder windows. Among the ten languages this screen removes Malayalam and Punjabi for Turbo, and Malayalam for large-v3. The two Turbo implementations share the screen.

For \fw{} Turbo, restricting the GPU panel to the eight screened languages gives $\gd=-5.49$ points with interval \ci{-13.60}{-0.19}. Including Punjabi yields $-4.17$ \ci{-12.06}{+1.15}. Including Malayalam as well yields $-3.62$ \ci{-10.68}{+1.24}. In Punjabi the development ratio is $1777/3457=51.40\%$. Removing two files flips eligibility in 49 of 435 possible pairs. The main criterion uses all 17 languages. We specified the 17-language comparison and run settings before decoding. The separate factorial test of prompting was still in progress.

\paragraph{CPU recordings.}
For the CPU panel, take successive sets of six eligible transcripts per language at ranks 201--230. Exclude previous files and text used in the first 90, repetition sets, GPU evaluation, logged inputs and development data. For text exclusion apply NFC, case folding and removal of whitespace and punctuation. We call the three consecutive sets B0, B1 and B2. B2 results for D and G were available before we added F. Appendix~\ref{app:halves} describes the prediction order. The 306 source files have distinct hashes and correspond to 208 source sentence identifiers across languages. We checked for exact file and same-language text reuse. We could not check for reuse where logs lack file identifiers.

\paragraph{Waveforms.}
Use 16\,kHz mono audio and append 4,800 zero samples after every file, including the last. For stress speech, append another 160,000 samples after every third file. The first gap is silent. The next contains Gaussian noise with positive-frequency coefficients divided by the square root of the frequency index, rescaled to about $-45$\,dBFS RMS. Repeat this alternation. The two conditions have the same reference. Clean and stress \gf{} changes correlate at 0.965 across the 51 CPU recordings.

\paragraph{Decoding.}
We request transcription, supply the language and use sequential inference without voice activity filtering or word timestamps. Temperatures are $(0,0.2,0.4,0.6,0.8,1.0)$. Thresholds are 2.4 for compression, $-1$ for average log probability and 0.6 for the probability of no speech. Even D can reset its prompt after a high-temperature attempt. The \ow{} Python interface differs from command-line settings that specify a beam. In \fw{} we use beam size five and five samples at positive temperatures. The CPU panel uses two host threads, a fresh model worker and a reset seed. The same integer seed does not equate random draws between libraries.

\begin{table*}[t]
\centering
\tabstart
\setlength{\tabcolsep}{4.8pt}
\begin{tabular}{@{}lrrrrrrr@{}}
\toprule
 & \multicolumn{3}{c}{CPU, CER (\%)} & \multicolumn{4}{c}{Reduction from Bytes to Pattern (points)}\\
\cmidrule(lr){2-4}\cmidrule(l){5-8}
Language & Default & Bytes & Pattern & CPU, \fw{} Turbo & GPU, \ow{} Turbo & GPU, \fw{} Turbo & GPU, \ow{} large-v3\\
\midrule
Tamil & 61.44 & 63.56 & 24.99 & $+38.57$ & $+36.41$ & $+33.48$ & $+34.99$\\
Thai & 18.40 & 19.10 & 12.19 & $+6.91$ & $+18.67$ & $+8.34$ & $+10.20$\\
Hindi & 25.98 & 24.38 & 11.93 & $+12.44$ & $+0.18$ & $+0.01$ & $+0.02$\\
Marathi & 55.82 & 41.08 & 40.80 & $+0.28$ & $+2.47$ & $-0.71$ & $+3.15$\\
Nepali & 30.31 & 33.47 & 35.42 & $-1.95$ & $+2.86$ & $+0.91$ & $+5.96$\\
Bengali & 49.52 & 55.90 & 55.90 & $0.00$ & $0.00$ & $0.00$ & $0.00$\\
Telugu & 45.31 & 42.66 & 42.64 & $+0.02$ & $-0.97$ & $+0.13$ & $-0.56$\\
Kannada & 47.14 & 44.17 & 45.12 & $-0.95$ & $-0.21$ & $0.00$ & $-0.19$\\
Punjabi & 66.37 & 65.24 & 64.45 & $+0.78$ & $-0.48$ & $-0.06$ & $-0.06$\\
Malayalam & 66.00 & 65.73 & 66.28 & $-0.54$ & $-1.95$ & $-0.38$ & $-1.01$\\
\midrule
English & 29.27 & 15.09 & 15.09 & $0.00$ & $0.00$ & $0.00$ & $0.00$\\
Mandarin & 18.79 & 12.72 & 12.72 & $0.00$ & $0.00$ & $0.00$ & $0.00$\\
Japanese & 14.09 & 10.64 & 10.64 & $0.00$ & $0.00$ & $0.00$ & $0.00$\\
Spanish & 5.24 & 1.60 & 1.60 & $0.00$ & $0.00$ & $0.00$ & $0.00$\\
Korean & 33.91 & 9.82 & 9.82 & $0.00$ & $0.00$ & $0.00$ & $0.00$\\
Arabic & 14.19 & 11.52 & 11.52 & $0.00$ & $0.00$ & $0.00$ & $0.00$\\
Russian & 4.64 & 3.54 & 3.54 & $0.00$ & $0.00$ & $0.00$ & $0.00$\\
\bottomrule
\end{tabular}
\caption{Individual languages in Figure~\ref{fig:languages}. Reductions use unrounded rates and the sign convention of Table~\ref{tab:main}. A positive value means fewer errors with Pattern. All comparisons of Bytes with Pattern keep the prompt off. The last seven languages are controls.}
\label{tab:perlang}
\end{table*}

\subsection{Scoring and uncertainty}
\label{app:scoring}
For \fleurs{} we NFC-normalize each string, lowercase it, replace characters in Unicode punctuation categories by spaces, collapse whitespace and strip. We remove remaining spaces in Thai, Mandarin and Japanese among these 17 languages. CER uses unit-cost edits on the resulting code points. We score each concatenation as a whole. Insertions can drive CER above 100\%.

Let $d_{\ell j}$ be the paired CER difference for language $\ell$ and observation $j$. We report
\begin{equation}
\bar d = \frac{1}{17}\sum_{\ell=1}^{17}
     \frac{1}{n_\ell}\sum_{j=1}^{n_\ell}d_{\ell j}.
\end{equation}
Each language contributes six observations per row in Table~\ref{tab:main}. On GPU we have two acoustic conditions and three seeds for one recording. On CPU we have both conditions for each of three recordings. We sample 17 languages with replacement per bootstrap draw. We use the 251st and 9,750th sorted means out of 10,000. The analysis fixes the language order and resets the pseudorandom seed to zero for each contrast.

Only nine language effects on \gf{} in the CPU panel are nonzero. As a sensitivity analysis, independently flip each of the nine signs. Of 512 patterns, 102 yield an absolute mean at least as large as the observed one. The two-sided proportion is 0.199 under sign exchangeability, a strong assumption here. A tie in medians or an interval containing zero does not show equivalence.

\begin{table}[t]
\centering\tabstart
\begin{tabular}{@{}lrrrrr@{}}
\toprule
Set & D & F & G & \gd{} & \gf{}\\
\midrule
B0 & 36.48 & 32.55 & 28.54 & $-7.94$ & $-4.01$\\
B1 & 34.44 & 31.26 & 27.40 & $-7.04$ & $-3.85$\\
B2 & 32.57 & 27.99 & 26.05 & $-6.51$ & $-1.94$\\
\midrule
Clean & 35.47 & 30.87 & 27.19 & $-8.29$ & $-3.68$\\
Stress & 33.52 & 30.34 & 27.48 & $-6.04$ & $-2.86$\\
\bottomrule
\end{tabular}
\caption{CPU recordings. The first three rows average conditions. The last two average recording sets. All rows give equal weight to each language.}
\label{tab:new}
\end{table}

Table~\ref{tab:new} shows that stress can reduce aggregate CER under D and F. For D, one optimal alignment gives 2.29 points more insertions, 3.98 points fewer deletions and 0.25 points fewer substitutions on average. The added pause can move the start of a decoder window and change the number of windows. The comparison measures the full intervention.

\paragraph{Reference sensitivity.}
One B2 Arabic file is truncated. Its 36,849 complete samples disagree with its nominal length of 37,873. We recorded the exception before decoding and kept the full reference. Exploratory listening also suggested restarts in B1 Tamil and a possible unread parenthetical in B1 Mandarin. We have no independent native-speaker adjudication. The primary scores keep the original references.

Dropping an entire affected concatenation in both conditions and reweighting the remaining sets within each language gives the following D, F and G means. Dropping Arabic alone gives 34.11, 30.23 and 26.96. Dropping Tamil alone gives 34.26, 30.38 and 26.93. Dropping all three gives 33.88, 30.04 and 26.59.

\paragraph{Deletions across possible alignments.}
For each cell of the edit-distance dynamic program, retain the minimum and maximum deletion counts among incoming transitions that attain the minimum edit cost. Add one to both counts along a deletion edge and take the extrema over tied edges. This computes bounds over all optimal alignments by induction. For two outputs, the lower bound for the difference subtracts the second maximum from the first minimum. Among the 27 new inputs with fewer attempts under G than F, five necessarily have more deletions under G, including two with fewer errors overall. Against D, G uses fewer attempts on 61 inputs. Of these, 23 necessarily have more deletions, including eight with fewer errors overall.

\section{Tracing changed attempts}
\label{app:halves}

\subsection{First divergence and selection}
An attempt is one request to the decoder at one temperature, irrespective of beam width. A window can contain several attempts. One chosen attempt can yield several timestamped segments. A skipped window can advance the audio without contributing scored text.

Table~\ref{tab:paths} compares stored traces from the GPU panel. We align from the start until the first visible divergence. Windows after this point need not cover the same audio. Two clean Telugu seed pairs with \fw{} Turbo agree on all six attempted candidates at the first changed window. The recorded selection scores and candidate pools indicate that F takes the sixth candidate while Z and G take the fifth. Both report temperature 1.0. The final temperature alone does not identify the chosen candidate.

\begin{table}[t]
\centering\tabstart
\begin{tabular}{@{}lrrrl@{}}
\toprule
Change & Same & Retry & Pick & CER W/T/L\\
\midrule
Z to G & 280 & 26 & 0 & 16/280/10\\
F to G & 180 & 124 & 2 & 88/186/32\\
F to Z & 176 & 128 & 2 & 83/182/41\\
\bottomrule
\end{tabular}
\caption{GPU recordings, 306 matched pairs per row. Same means no visible path difference. The next columns distinguish a different retry decision from a different choice after exhaustion. The last column counts gains, ties and losses for the second method.}
\label{tab:paths}
\end{table}

For the CPU panel, we recorded predictions from the G paths before inspecting the corresponding F results. The predicted unchanged counts in B0, B1 and B2 were 25, 24 and 26 out of 34. All were confirmed. In each set, more than half the languages had both conditions predicted to agree. A zero median change follows even if every remaining case changes in the same direction. The argument says nothing about the mean.

\subsection{A local improvement and a later loss}
Let $u$ and $v$ denote the text at the first changed window under Z and G, and let $s$ and $t$ denote their respective continuations. For the common prefix, let $E(u,s)$ be total edit distance after concatenating and normalizing in the original library's order. The change equals
\begin{align}
 &E(v,s)-E(u,s) \nonumber\\
 &\qquad{}+ E(v,t)-E(v,s).
 \label{eq:splice}
\end{align}
We can instead hold $t$ fixed when comparing the two local texts and $u$ fixed when comparing continuations. These hybrid strings need not be reachable decoder outputs. The two decompositions separate changes in the score without assuming independent errors.

For each 16-code-point substring $a$, let $n_h(a)$ and $n_r(a)$ count its occurrences in the normalized window and full reference. We sum
$\max\{0,n_h(a)-\max(1,n_r(a))\}$
over distinct substrings, counting overlapping starts. We require a unique alignment of retained segments to their windows and recover the stored total edit distances before splicing. All 26 changed G versus Z pairs pass these checks. Four pairs improve locally with either continuation but lose overall. Three show the converse. In ten pairs the total absolute change exceeds the edit distance between the two local replacements with either fixed suffix, so the triangle inequality rules out a wholly local explanation.

On clean Malayalam speech with \ow{} Turbo and seed zero, Z and G agree on three zero-temperature attempts after the first changed window. They next differ on a sampled attempt at temperature 0.2. To test one possible cause, we fix a synthetic audio encoding and prompt in Turbo with CTranslate2 4.9.4 on CPU. We run the same greedy request and two sampling requests at temperatures 0.2 and 0.8 from a new worker for each of three seeds. Each sampling request returns five candidates.

Inserting another greedy request preserves both subsequent sets of candidates at all three seeds. Inserting a sampled request at 0.4 changes both sets at every seed. Resetting the seed after this insertion restores all six sets. This is a controlled test of a possible mechanism. The GPU logs lack a complete trace of random states, so we cannot assign individual GPU losses to that mechanism alone.

\paragraph{Checks on fixed text.}
For Table~\ref{tab:spare}, we use zero-temperature candidates from a separate development set decoded with a different fallback rule. We count each candidate once per attempt. To check the influence of repeated text, we group the 7,141 attempts by candidate string. All occurrences of a given string agree on the excess group and all three flags. Among 2,512 distinct strings, the byte check and G flag 186 and 27 of 213 in the middle group, and 107 and 106 of 107 in the highest group. The two unflagged attempts in the highest group are the same Bengali text from two seeds. Nine of its 17 possible starts count as excess.

\paragraph{When the recording contains extra speech.}
The 481 candidates flagged only by the byte rule in the middle group reduce to 159 distinct strings. For each candidate, we took the longest nonoverlapping repeat extending from an excess 16-character match. We compared passages of at least 32 code points against the source sentences. For 18 strings (64 attempts), a unique nearest source sentence was within 20\% of the repeated passage length in edit distance. These matches point to six files. Listening suggested extra readings within those files. Duplicating each of the six scripts once reduces the excess count in 80 of the 481 attempts and eliminates it in nine. This checks sensitivity to the written script. It does not place a candidate at a particular point in the audio.

\paragraph{Following the first disagreement.}
\label{app:runs}
We also compare F and G on the GPU speech panel. Of the 126 pairs with different paths in Table~\ref{tab:paths}, we recover the original total edit counts from retained text for 124. On the first changed window, G leaves more excess copies than F in 35 pairs, fewer in two and the same count in 87. All 35 increases end in the middle group of Table~\ref{tab:spare}. In 21 of these pairs the programs even resume at the same point in the audio. Across the 35 pairs, error over the entire recording falls in 20 and rises in 15. These counts describe the first difference in retained text at the changed window. Later windows may differ too.

In a second, exploratory check we look for the same string immediately repeated at least three times. After normalization we remove spaces and consider strings of 1 to 64 code points whose complete copies span at least 16 positions. The Thai example in the main text illustrates what this screen finds. Its original byte score is $656/253=2.59$. The rank score is $222/156=1.42$ on the whole candidate and $111/76=1.46$ on the second half. Keeping the preceding text fixed and increasing the terminal run from zero, the byte check first fires at nine copies, G at 30 and Z at 66. Only the candidate with 14 copies came from this recorded attempt.

Among the 124 paired windows above, the screen finds such a run only in G in 23 pairs, only in F in two and in both in two. The 23 cases involve 17 distinct candidates. At the point of disagreement both programs reach the same candidate. The byte check flags it and G retains it. Nine of the 23 end with fewer errors over the whole recording and 14 with more. On complete transcripts from the 102 new inputs we find such runs in nine D outputs, one F output and six G outputs. People can themselves repeat words, so these are counts of text patterns.

\paragraph{Deletions on CPU recordings.}
\label{app:tails}
We divide each change in edit counts by the reference length of that input and average. One minimum-cost alignment gives changes of $-2.507$ points from deletions, $+0.215$ from insertions and $-0.976$ from substitutions for \gf{}. Allowing every optimal alignment gives a range of $-2.686$ to $-2.316$ points for deletions, with identical text aligned identically. These bounds describe alignment ambiguity. Two of the five inputs with a definite increase in deletions have fewer total errors. Excluding the five high-gain concatenations identified in Section~\ref{sec:results} leaves a mean deletion change between $-0.111$ and $+0.176$ points.

\paragraph{How unrelated text can mask deletions.}
In the Kannada example the last source clip ends at 93.40\,s. The two outputs agree up to a segment starting at 98.62\,s. Over the remaining noise F emits three normalized characters and G emits 89. These extra characters can turn deletions into substitutions or chance matches. Dropping both endings removes the difference in errors.

In one Nepali example G makes 23 fewer errors than F but has at least 98 more deletions. Holding either transcript fixed up to 82.84\,s and changing just its ending from F to G saves 30 edits and adds 98 to 108 deletions. That boundary falls 0.60\,s before the end of the last source clip. Across the CPU panel, dropping segments whose reported start is at or after the end of the last clip moves \gf{} from $-3.27$ to $-3.33$ points and \gd{} from $-7.16$ to $-3.87$. These cuts use estimated times and serve only to locate sensitivity to the added tail.

\paragraph{Was a whole utterance lost?}
We keep the score on the six utterances together. For each utterance we find the smallest and largest number of its characters that any optimal alignment deletes. A space between two recordings belongs to neither. We compare the resulting ranges across systems. For instance, if one range ends below 90\% and the other starts at or above it, every optimal path gives the same direction of change at this cutoff.

The 306 source recordings give 612 observations, counting each under both acoustic conditions. Among these, only one moves from below 90\% deleted with F to at least 90\% with G under every optimal alignment. None moves the other way with this guarantee. The one case is a Marathi sentence about entrance fees for a national park. F loses 4--6 of its 102 characters, G loses 92--93, yet the full transcript has seven fewer errors. At 80\%, two observations cross upward and nine cross downward. Both upward crossings involve that same sentence.

With the prompt on, one observation crosses upward at 90\% when we switch from D to H. None crosses downward. At 80\% we find one upward and nine downward crossings. For the two changes together, G versus D, the counts at 90\% are nine upward and six downward. Across the full panel the number of observations with at least 90\% deleted ranges from 17 to 41 for D, 18 to 41 for F, 19 to 34 for G, 18 to 34 for H and 18 to 35 for N. These are marginal bounds for individual utterances. Their extremes need not all occur on the same path.

\paragraph{A stricter flag can let a repetition through.}
\label{app:empty}
In clean English block B1, the last speaker says a sentence about the Schengen zone once. With 1.40\,s of audio left, D and H draw the same six candidates. The first contains eleven full copies of a misheard sentence and part of a twelfth. Its average log probability of $-0.348$ is the highest of the six. Both checks flag it. The last candidate, also repetitive, scores 2.317 on bytes and 4.563 under the new check.

D has just one unflagged candidate, the last one. H has none. The library therefore lets H choose from all six, bringing the first candidate back into contention. Both transcripts had twelve errors before this window. D finishes with 135 and H with 824. A second example, clean Thai block B2, has 0.40\,s left. Here H admits one extra candidate, changing the choice from the fifth draw to the fourth. Errors rise from 72 to 236. No additional draw accounts for either change.

These are the only two inputs in which D and H first diverge in their choice after six draws. Removing segments that start at or beyond the waveform end brings the English counts to 22 and 158 and the Thai counts to 72 and 102. Across all 102 inputs, the H minus D difference moves from $-1.66$ to $-2.52$ points. Cutting at the end of the final source clip gives $-2.98$. The analogous G minus N values are $-1.45$, $-1.45$ and $-1.36$. All main scores keep every segment.

\paragraph{A missing news item.}
In a different Nepali comparison, we keep the prompt on. In clean block B2 the first candidate has a byte ratio of 2.412 and a rank score of 1.417. D tries twice more. H accepts this candidate immediately. Both advance to 11.84\,s, then their start times separate. Each later window on both paths takes a single attempt, with both compression checks in agreement.

Between 33.96 and 43.26\,s a speaker reports that an emergency office received no reports of damage. D transcribes the item in a segment timed at 33.84--42.84\,s. H goes straight from a winter crossing to a cruise. Of 105 reference characters in the news item, 1--2 are deleted under D and 102--103 under H. Inserting D's segment before H's cruise segment reduces H's errors from 306 to 222. Removing it from D raises D's errors from 205 to 289. Both text edits change the score by 84 errors.

\subsection{How much do the halves add?}
On the GPU recordings the whole-string check Z gives mean CER of 27.04\%, 27.79\% and 25.01\% for \ow{} Turbo, \fw{} Turbo and \ow{} large-v3 respectively. The corresponding differences for \gz{} are $-0.020$ \ci{-0.074}{+0.022}, $-0.128$ \ci{-0.458}{+0.074} and $+0.006$ \ci{-0.119}{+0.137} points. Every interval includes zero. We also measure repetition within a window. A retained window counts when later occurrences of exact 32-code-point substrings cover more than one eighth of its positions and its whole-text rank score is at most 2.4. This criterion partly depends on the detector and cannot serve as independent truth.

\begin{table}[t]
\centering\tabstart
\begin{tabular}{@{}lrrr@{}}
\toprule
Setup & Decoded & Local & Severe\\
\midrule
\ow{} Turbo & 2,068/2,069 & 27/18 & 4/1\\
\fw{} Turbo & 2,008/2,011 & 25/14 & 4/1\\
\ow{} large-v3 & 2,157/2,151 & 20/12 & 8/0\\
\bottomrule
\end{tabular}
\caption{GPU counts for Z/G. Decoded windows include two with no retained text per rule in \ow{} large-v3. The severe diagnostic requires at least 32 non-space code points and excess copies at more than half of the possible 16-character starts.}
\label{tab:local}
\end{table}

Table~\ref{tab:local} shows fewer local repeats in each setup. None of the three reductions reaches 50\%. Selection materially changes this diagnostic. On development speech, restricting the analysis to the 180 jobs selected for a possible change cuts the count from 467 to 215. Across all 1,093 jobs it falls from 1,508 to 1,256, a reduction of 16.7\%. In both analyses we join the segments in each window and trim the result.

\paragraph{Checking coverage on development speech.}
Replaying 53,552 stored attempts with zlib 1.3 identifies 179 jobs with a possible new flag. The selected 180 include all 179. All 21 additional negative controls agreed. On 828 jobs with independent complete results, selective reconstruction matches attempted text, retained text and error rates. Some numerical fields differ for 125 jobs. We recompute scores from text where possible. The main D, F, Z and G comparisons use complete paired runs.

Without trimming the joined text, the selected jobs give 469 local repeats before adding the halves and 219 after. Substituting zlib-ng 2.3.3 in compatibility mode changes 219 to 218. We distinguish stored decisions from scores recomputed with a specified library.

\section{Alternatives to the check}
\label{app:alternatives}

\subsection{Can a different threshold do the same thing?}
\label{app:threshold}
On all 488 G attempts from the CPU panel, the checks agree on 387 negatives and 45 positives. Only the byte check flags the remaining 56. These directions might suggest that one could reproduce G by relaxing the byte threshold.

Consider attempts eight and nine on B0 clean Kannada, counting from one. The byte scores are 3.2368 and 3.6190. G scores them at 3.1500 and 2.0645. A rule that flags the first on the basis of its byte score must flag the second. G flags only the first. This contradiction holds even for a threshold chosen separately for this recording.

\begin{table}[t]
\centering\tabstart
\begin{tabular}{@{}lrrr@{}}
\toprule
Fixed candidates & Global & Language & Input\\
\midrule
First only (102) & 0 & 0 & 0\\
F path (682) & 10 & 4 & 2\\
G path (488) & 6 & 3 & 1\\
\bottomrule
\end{tabular}
\caption{Minimum disagreements with G at 2.4 when varying the byte threshold globally, by language or by recording and condition. First only uses the first attempt of the first window on each input. Sets overlap.}
\label{tab:th}
\end{table}

For each group, sort candidates by stored byte score and sweep every possible cut without separating ties. Disjoint inverted pairs give matching lower bounds on disagreement. Table~\ref{tab:th} shows why a first-window test would miss the contradiction. These are fixed-candidate decisions. A threshold change could move subsequent attempts off the original path.

\paragraph{Changing the threshold of G.}
On development speech we decoded \ow{} Turbo under five rank thresholds for 17 languages, two conditions and three seeds. Thresholds of 2.0, 2.2, 2.4, 2.6 and 2.8 gave mean CERs of 25.463, 25.505, 25.512, 25.548 and 25.504\%. Moving from 2.4 to 2.8 helps Telugu by 1.33 points and hurts Marathi by 1.26. We use the same cutoff of 2.4 in every language.

\subsection{Prompt interactions}
To check whether the two steps from D to G act independently, we use a separate factorial comparison on development speech. Table~\ref{tab:factorial} includes H, the same check as G with the prompt on.

\begin{table}[t]
\centering\tabstart
\begin{tabular}{@{}lrrrr@{}}
\toprule
Setup & D & F & H & G\\
\midrule
\ow{} Turbo & 31.05 & 28.51 & 28.64 & 25.51\\
\fw{} Turbo & 29.49 & 29.09 & 28.22 & 26.94\\
\bottomrule
\end{tabular}
\caption{Mean CER in the factorial comparison on development speech in 17 languages. D and H use prior text. F and G disable it. D and F use bytes. H and G use ranks and halves.}
\label{tab:factorial}
\end{table}

In \fw{}, changing the check with the prompt on improves CER by 1.27 points, compared with 2.15 with the prompt off. Thus attributing parts of the total to each change depends on the order of the comparison. On the main GPU panel only three of 51 setup and language pairs lose more than two points from D to G. In \ow{} Turbo Japanese the 5.10-point loss occurs entirely at the prompt step. In \fw{} Turbo Punjabi and Marathi the prompt step accounts for 6.35 out of 6.40 and 1.95 out of 2.66 points, respectively.

\subsection{Keeping the prompt or removing the check}
\label{app:direct}
\begin{table}[t]
\centering\tabstart
\begin{tabular}{@{}lrrrrr@{}}
\toprule
Recording & Length & D & F & G & N\\
\midrule
Tamil, clean & 914 & 692 & 692 & 350 & 350\\
Mandarin, stress & 264 & 14 & 83 & 83 & 271\\
Kannada, stress & 741 & 282 & 261 & 328 & 375\\
\bottomrule
\end{tabular}
\caption{Reference characters and observed edit counts. In Tamil all of the gain over F survives with N. In Mandarin the check prevents 188 insertions, yet the default prompt helps even more.}
\label{tab:off}
\end{table}

Two additional comparisons on the CPU panel are exploratory. We replaced the byte check while retaining the default prompt (H versus D). We also disabled the compression test with the prompt off (N versus G). All 102 inputs have measured outputs. We first measured N for the 15 inputs flagged by G and three controls. All 84 remaining inputs followed the predicted G path when we measured them.

Each pair uses the same six files, waveform, model and seed. We repeated 37 D calls and six G calls. D includes all 31 cases of a possible flag difference and one unaffected input per block and condition. G includes one control per block and condition. All 43 repeats reproduced the attempts and output at the recorded precision. Each setting contributes one observation per input.

With the prompt on, both checks agree throughout 71 runs. In one more, a flag differs but the recorded path stays the same. H needs fewer attempts on 28 inputs. The remaining two have a change in the final choice with no change in the number of attempts (Appendix~\ref{app:empty}). Across all inputs H reduces deletions by 2,774 and substitutions by 678 while adding 1,674 insertions on the recorded alignments.

\begin{table}[t]
\centering\tabstart
\begin{tabular}{@{}lrr@{}}
\toprule
 & H minus D & G minus N\\
\midrule
All languages & $-1.66$ & $-1.45$\\
Median language & $0.00$ & $0.00$\\
Clean & $-1.10$ & $-0.67$\\
Stress & $-2.23$ & $-2.22$\\
Smallest leave-one-out mean & $-2.72$ & $-1.55$\\
Largest leave-one-out mean & $+0.17$ & $-0.80$\\
\midrule
Languages & 6 / 6 / 5 & 5 / 11 / 1\\
Inputs & 20 / 72 / 10 & 11 / 87 / 4\\
\bottomrule
\end{tabular}
\caption{Follow-ups on the same 17 languages. The first six rows give changes in CER points. Leave-one-out drops a language. Counts are better, tied and worse for the first system in each pair.}
\label{tab:direct}
\end{table}

Table~\ref{tab:direct} reports both contrasts. The largest advantages of retaining the check over N are 11.87 points in Mandarin and 7.16 in Malayalam. In Telugu G loses 0.14 points. The smallest gain after removing any one language is 0.80 points.

We resample the 17 languages together with their six observations 20,000 times using seed 231223. We take the 2.5th and 97.5th percentiles with linear interpolation. The difference between the effects of switching checks with and without the prompt, $(H-D)-(G-F)$, is $+1.61$ points \ci{-0.20}{+3.90}. This describes dependence on the prompt in these data. We keep the original bootstrap draws for the primary comparisons in Table~\ref{tab:main}.

\subsection{Other detectors in the same fallback loop}
The following comparison used the same speech as the GPU evaluation, with separate matched runs of G. We match language, condition, seed and execution session. We do not substitute G results from another session even when the settings have the same name. For example, the \fw{} Turbo G mean is 27.79\% here and 27.66\% in Table~\ref{tab:main}.

\paragraph{Character periods.}
We adapt the SGLang-Omni test \citep{sglangomni}. After NFKC and case folding, retain alphanumeric characters and combining marks. Look for three consecutive copies of an 8--128-unit pattern, with an exception for a single Latin word. The original service can instead use a one-time prompt reset for recovery.

\paragraph{Token periods.}
We adapt the CrisperWhisper token-loop check \citep{crisperloop}. For a pattern of one or two tokens, require eight consecutive copies. For three tokens require four, and for four through 24 tokens require three. We retokenize decoded text, which may not recover the generated token IDs. The original repair can rewind and block a token. Here we keep Whisper's retry policy.

\paragraph{Per-language calibration.}
We form windows of development references by duration. For each language, sort the $n$ byte scores in ascending order and select the score with zero-based index $\lfloor 0.99(n-1)\rfloor$. This uses reference text and language-specific calibration. All three alternatives and G keep the prompt off.

\begin{table}[t]
\centering\tabstart
\begin{tabular}{@{}lrrr@{}}
\toprule
Setup & Character & Token & Calibrated\\
\midrule
\ow{} Turbo & $+0.089$ & $+0.145$ & $-0.0003$\\
\fw{} Turbo & $-0.320$ & $-0.044$ & $+0.059$\\
\ow{} large-v3 & $+0.129$ & $-0.123$ & $+0.289$\\
\bottomrule
\end{tabular}
\caption{G minus each comparison in CER points, 17 languages and three shared seeds. A positive value favors the alternative. These are comparisons of adapted checks in a common decoder.}
\label{tab:alternatives}
\end{table}

Table~\ref{tab:alternatives} averages all 17 languages. Consider \fw{} Turbo on the eight languages that pass the screen. The token rule beats G in Bengali and Kannada and ties it in the other six. In Telugu, nine extra errors in one run cancel nine fewer in another. G minus the token rule averages $+0.03619$ CER points on this subset. Enumerating all $8^8$ ordered language resamples gives a 95\% interval of $[0,+0.08826]$ points. The probability of drawing only ties is $(6/8)^8$.

\paragraph{No fallback.}
A separate arm retains the default prompt and allows only temperature zero. This disables confidence retries as well as compression retries. \ow{} then uses greedy search and \fw{} still uses a beam of five. At the single shared seed, G lowers 17-language mean CER by 13.36, 5.84 and 97.72 points in the order of Table~\ref{tab:alternatives}. The large-v3 mean is especially sensitive to an insertion loop in Spanish. A single-temperature decoder can work well for Tamil and fail elsewhere. This control differs from N in Section~\ref{sec:disable}.

\paragraph{Why we omit a direct contrastive claim.}
We examined a local implementation inspired by Whisper-CD \citep{whispercd2026}. It normalizes each negative branch before mixing. The published logit mixture can give a different ranking. Consider equal positive logits and three negative branches with exponentiated logits $(100,1),(1,4),(1,4)$. Averaging at temperature one gives $(34,3)$, while averaging normalized probabilities gives $(234/505,271/505)$. Penalizing the larger component reverses the choice. This example rules out treating the local variant as an exact reproduction. We draw no conclusion about the relative accuracy of the published decoder.

\section{Repetition and continuous speech}
\label{app:repeat}

\subsection{Different readings of the same words}
We use three constructed recordings per language in Mandarin, English, Spanish, Hindi, Japanese, Korean, Tamil and Thai. Each alternates 12 filler sentences with 12 sentences read two or three times consecutively. Each reading uses a different source file. We align the recognized text with the reference for the full recording and use the reference spans to score the repeated readings. The filler text contributes to CER but has no repeated-reading span.

Under a minimum-cost alignment, a character counts as matched only when its value agrees with the corresponding character in the transcript. Substitutions receive no credit. We average the fraction of readings reaching a given threshold within each run, then average over the three recordings and three seeds per language, then languages.

\begin{table}[t]
\centering\tabstart
\begin{tabular}{@{}llrrr@{}}
\toprule
Setup & Statistic & D & F & G\\
\midrule
\ow{} Turbo & CER & 28.60 & 23.34 & 15.21\\
 & Half & 72.34 & 77.48 & 88.13\\
 & All & 29.78 & 29.45 & 29.99\\
\midrule
\fw{} Turbo & CER & 25.58 & 21.34 & 15.54\\
 & Half & 76.37 & 80.92 & 89.09\\
 & All & 27.58 & 30.44 & 30.08\\
\midrule
\ow{} large-v3 & CER & 37.47 & 21.70 & 13.94\\
 & Half & 68.27 & 78.94 & 89.72\\
 & All & 23.78 & 32.11 & 32.68\\
\bottomrule
\end{tabular}
\caption{Repeated readings, percentages. Half and All require matches for at least half or all of the reference characters in a reading. Extra recognized characters may still occur.}
\label{tab:repeat}
\end{table}

Table~\ref{tab:repeat} gives little separation between F and G on the strictest measure. In \fw{} Turbo, for instance, the fraction with all reference characters matched falls by 0.36 points. Tied alignments can assign matches to different copies. The statistic cannot identify which speaker was recognized.

\paragraph{How much can an alignment change the answer?}
Suppose the reference contains two readings of \texttt{aa} and the transcript contains just \texttt{aa}. Two deletions suffice. Aligning both letters to one reading gives one full match. Aligning a letter to each gives two half matches and no full match. We compute the smallest and largest possible number of qualifying readings over all optimal alignments of the full recording. We compute this range separately at the half and full thresholds.

For each cell of the usual edit-distance table, first minimize edits. Among ties, keep the lexicographically largest pair $(c,h)$, where $c$ counts qualifying readings already finished and $h$ counts matching characters in the current reading. On leaving a reading, add one to $c$ if $h$ reaches its threshold and reset $h$ to zero. An advantage of one finished reading cannot be reversed within the current reading, which can add at most one. With equal $c$, additional matches can only help. This proves the update by induction. Keeping the smallest pair gives the other extreme.

For equal transcripts we use the same alignment. Otherwise we subtract the largest F count from the smallest G count for a lower bound and do the opposite for the upper bound. We convert counts to percentages within each recording before averaging. Table~\ref{tab:bounds} gives the ranges. The mean gain at the half threshold stays positive in every setup. The full threshold is much less stable.

\begin{table}[t]
\centering\tabstart
\begin{tabular}{@{}lrr@{}}
\toprule
Setup & Half & All\\
\midrule
\ow{} Turbo & $[9.41,11.85]$ & $[-1.15,2.09]$\\
\fw{} Turbo & $[7.09,8.93]$ & $[-1.16,0.43]$\\
\ow{} large-v3 & $[10.24,11.66]$ & $[0.04,1.30]$\\
\bottomrule
\end{tabular}
\caption{Change in the share of matched readings, G minus F in percentage points. The ranges vary only the choice among minimum-edit alignments of fixed texts.}
\label{tab:bounds}
\end{table}

\paragraph{Counting intact copies.}
We also search the full normalized transcript for the repeated sentence with spaces removed. We count the largest number of disjoint matches. In a sensitivity check a match may differ from the sentence by at most a specified fraction of its length in edits, rounded down. Take the earliest possible end of a match and repeat on the suffix. This leaves at least as much room for the remaining matches as any other first choice.

The 288 sentence groups each appear under three setups and three seeds. We count a success when the number of matches equals the scripted count. Repeating the search on the reference gives the intended count in every case, and removing the target readings gives zero matches at all four tolerances.

\begin{table}[t]
\centering\tabstart
\begin{tabular}{@{}rrrrr@{}}
\toprule
Tolerance & F & G & G only & F only\\
\midrule
0\% & 554 & 555 & 31 & 30\\
10\% & 1,223 & 1,334 & 169 & 58\\
20\% & 1,532 & 1,835 & 368 & 65\\
30\% & 1,646 & 1,984 & 406 & 68\\
\bottomrule
\end{tabular}
\caption{Matching the intended count in 2,592 paired comparisons of 288 sentences. Only the first row requires an uninterrupted exact copy.}
\label{tab:copies}
\end{table}

At zero tolerance 96 comparisons give different counts, covering 41 sentences. G gets the count right where F misses in 31 comparisons, and the converse holds in 30. Both miss in the remaining 35. Allowing minor errors changes the balance (Table~\ref{tab:copies}). This diagnostic permits a match anywhere in the transcript.

\paragraph{What was actually spoken?}
All 611 reading slots use different audio files with distinct waveforms. The 41 sentences above and the 47 with a disagreement over a fully matched reference span overlap in 40 sentences. Together they cover 48 sentences and 110 original files. For each sentence we assembled the source readings in order. We also included eight single readings, three suspected retakes and one sentence with extra text in both systems. A multimodal model given audio without transcripts counted complete readings. A second model checked individual clips. Their counts agreed for 58 of 60 questions and matched the file count on all 48 disagreement items. These are targeted machine checks, with no human accuracy estimate.

Some files contain a second take. Adding one reading to each of the three suspected retakes still leaves a minimum half-match gain of 6.75 points across setups. We also screened for repeated passages using local matches of short-term speech spectra and for unusual duration within a group. Leaving out all 83 flagged groups while retaining the full reference for alignment leaves 205 groups with 438 reading slots. The minimum gain is then 6.97 points. Neither sensitivity check changes the primary references.

\subsection{Beyond concatenated read speech}
\label{app:external}

\paragraph{English.}
We rescore the stored outputs for four Rev16 podcasts \citep{radford2023whisper}, four Earnings-21 calls \citep{delrio2021earnings}, five Earnings-22 calls \citep{delrio2022earnings22} and seven TED-LIUM talks \citep{hernandez2018tedlium}. The 576 output records correspond to 20 recordings reused across configurations and seeds. The original aggregation combines files within each set and weights seeds equally. We recover those pooled CERs and word error rates (WERs) from the scored text. We also compare alignments separated by file to avoid matches across a boundary.

\begin{table}[t]
\centering\tabstart
\begin{tabular}{@{}llrr@{}}
\toprule
Set & Library & \fd{} & \gf{}\\
\midrule
Rev16 & \ow{} & $-0.214$ & 0\\
Rev16 & \fw{} & $-0.184$ & 0\\
Earnings-21 & \ow{} & $-0.444$ & $-0.003$\\
Earnings-21 & \fw{} & $-1.065$ & 0\\
Earnings-22 & \ow{} & $-0.077$ & 0\\
TED-LIUM & \ow{} & $+0.223$ & 0\\
\bottomrule
\end{tabular}
\caption{Natural long-form English, paired differences in CER points. The \fw{} Earnings-21 check comparison spans sessions. Both checks produce identical time-stamped transcripts on all 12 recording--seed pairs.}
\label{tab:english}
\end{table}

Almost all differences in Table~\ref{tab:english} occur at the prompt step. With \ow{} on Earnings-21 the slight CER improvement for G over F accompanies a WER increase of 0.0014 points. On TED-LIUM, relative to D both F and G increase WER by about 0.326 points using the original pooling. With separate file alignments, it rises by 0.335 points, including 0.463 points more deletions and 0.165 points fewer insertions. These comparisons cannot support a universal recommendation to disable prompting.

\paragraph{IndicVoices.}
For conversations in 11 languages \citep{javed2024indicvoices}, we identify 297 unique run keys and collapse 66 redundant copies with matching file scores. The language-weighted \gf{} means are $-4.34$, $-2.18$ and $-3.59$ points for \ow{} Turbo, \fw{} Turbo and \ow{} large-v3. Without Tamil they become $-1.75$, $-0.22$ and $-0.93$. The two Turbo comparisons span execution sessions. All 33 large-v3 pairs are matched within sessions.

Reference intervals cover 51.5\% of the audio duration after clipping. This tells us how far the annotations extend in time. It gives no estimate of the proportion of words missing. The triangle inequality allows a check on sensitivity. Changing a reference by at most $k$ edits changes each system's distance by at most $k$, hence the distance difference by at most $2k$. We also allow the denominator to vary by $k$ and round the bounds upward. For $k$ equal to 1\% of each reference length rounded down, the upper bounds are $-2.314$, $-0.166$ and $-1.568$ points. At 2\% they are $-0.245$, $+1.902$ and $+0.500$. We have no evidence that the references meet either tolerance.

\subsection{Conversation and video speech}
\label{app:transfer}
We chose Tamil and Thai after the read-speech comparison to ask whether its gains carry beyond assembled readings. We fixed the source files, four conditions, scoring rules and primary contrast before decoding this panel.

\paragraph{Tamil.}
We use all 93 original Tamil test waveforms in Indic DiarBench \citep{mehendale2026indic}. They cover 9.98 hours from 64 source recordings. The release includes 52 near-field files from 23 recordings, 20 far-field recordings and 21 recordings from other settings. Close and distant microphones create different conditions even within conversational speech. We retain silences and overlapping speakers.

The 10,474 reference intervals cover 91.1\% of the waveform duration. At least two distinct speaker labels are active for 11.3\% of the duration, or 12.4\% of the annotated time. We clip intervals to the audio for this calculation. Nineteen files have an annotation extending outside the waveform. We retain the original transcripts and also score the subset free of this issue.

\paragraph{Thai.}
TVSpeech \citep{sirichotedumrong2026typhoon} contains 570 clips selected from public videos. Within each video we sort clips by source time. We join successive clips only if their millisecond endpoints agree exactly and each contains exactly 16 samples per millisecond at 16\,kHz. A gap, overlap or inconsistent length ends a run. We keep every maximal run lasting at least 60\,s. This uses 316 clips in 59 nonoverlapping runs from 11 videos, totaling 2.16 hours. We add no gaps or smoothing.

At two of 257 joins the amplitude change exceeds the 99th percentile of adjacent-sample changes within a quarter second on either side. The endpoints and waveform checks support adjacency in the released material. Earlier production edits may remain. We therefore describe these inputs as restored video excerpts.

\paragraph{Decoding and scoring.}
We supply the language and use sequential \fw{} Turbo on a Tesla T4 in half precision. For each input we run D, F, G and H in randomized order with fresh model instances and seed zero. We retain the standard temperature sequence, disable voice activity filtering and keep the same weights throughout. We compare the flags, selected candidates and segment metadata with a separate replay of the retry rule.

We transcribe each file or restored run as one stream. We order reference turns by start time, breaking ties by published order. For Tamil we remove bracketed annotations and spelling glosses, retaining the surrounding native-script text. For Thai we remove the non-speech tag. The primary text uses the same case, punctuation and spacing rules as \fleurs{}. We pool errors and reference lengths within each source, then average source CERs equally within a language. Each interval uses the middle 95\% of 20,000 paired resamples of sources. Eleven videos supply only eleven units of variation. We keep the two languages separate.

\begin{table*}[t]
\centering\tabstart
\begin{tabular}{@{}llrrrrrr@{}}
\toprule
 & Comparison & Change & 95\% interval & Better & Equal & Worse & Leave one out\\
\midrule
Tamil & G minus F & $-20.41$ & \ci{-22.54}{-18.35} & 64 & 0 & 0 & \ci{-20.74}{-19.99}\\
 & G minus D & $-20.33$ & \ci{-22.41}{-18.30} & 64 & 0 & 0 & \ci{-20.65}{-19.91}\\
 & H minus D & $-18.49$ & \ci{-20.54}{-16.46} & 64 & 0 & 0 & \ci{-18.78}{-18.10}\\
 & F minus D & $+0.08$ & \ci{-0.07}{+0.25} & 7 & 47 & 10 & \ci{+0.04}{+0.11}\\
\midrule
Thai & G minus F & $-8.11$ & \ci{-11.68}{-4.52} & 9 & 2 & 0 & \ci{-8.92}{-7.23}\\
 & G minus D & $-8.02$ & \ci{-13.31}{-3.31} & 9 & 0 & 2 & \ci{-9.15}{-6.20}\\
 & H minus D & $-6.72$ & \ci{-12.46}{-1.04} & 8 & 1 & 2 & \ci{-8.55}{-4.79}\\
 & F minus D & $+0.09$ & \ci{-5.19}{+4.86} & 5 & 0 & 6 & \ci{-1.62}{+2.12}\\
\bottomrule
\end{tabular}
\caption{Changes in character error rate on continuous speech in percentage points. Each source gets one vote. Better, equal and worse describe the first system relative to the second. The last column gives the range of means after leaving out each source in turn. Comparing H with D changes only the check while keeping the prompt.}
\label{tab:transfer}
\end{table*}

\paragraph{Does the choice of reference matter?}
Table~\ref{tab:transfer} reports the paired results. Switching from F to G helps on all 93 Tamil files. On Thai it helps on 51 files, ties on five and hurts on three. The three losses are five, two and three edits in videos that gain overall. Pooling errors and lengths over the entire language instead of weighting sources equally gives changes of $-20.36$ points in Tamil and $-11.26$ in Thai.

In Tamil the reduction is 23.49 points for near-field speech, 18.45 for far-field speech and 18.91 for the other sources. Across the 74 files with all intervals within the waveform, the reduction is 20.51 points. Ordering overlapping turns by end time yields 20.37 points on the full set. Keeping literal annotation text gives 16.31 and removing spaces gives 21.89. The Thai difference changes by less than 0.01 points under these alternatives.

On one optimal character alignment in Tamil, deletion errors fall by 26.37 points. Insertions rise by 2.89 points and substitutions by 3.07. All three terms fall in Thai, by 3.93, 0.89 and 3.29 points, respectively. The split depends on the alignment, even though the sum does not.

\paragraph{What survives when we scramble the text?}
The high Tamil word error rate motivated the following diagnostic after scoring. We split each normalized output into extended grapheme clusters, groups that keep marks with the characters they modify. We preserve every character, including spaces. One intervention moves the first half of these groups to the end. Another randomly permutes all groups within a file eight times. We score each altered output against the original reference. Table~\ref{tab:ordering} uses the same source weights for each permutation.

\begin{table}[t]
\centering\tabstart
\begin{tabular}{@{}llrrr@{}}
\toprule
& & Original & Rotated & Shuffled\\
\midrule
Tamil & F & 84.82 & 85.40 & 85.98\\
& G & 64.41 & 72.92 & 75.65\\
& \gf{} & $-20.41$ & $-12.48$ & $-10.33$\\
\midrule
Thai & F & 28.66 & 84.31 & 86.03\\
& G & 20.55 & 84.23 & 86.05\\
& \gf{} & $-8.11$ & $-0.09$ & $+0.02$\\
\bottomrule
\end{tabular}
\caption{Mean character error rates (\%) and paired differences in points. Shuffled averages eight permutations. Their differences range from $-10.35$ to $-10.28$ in Tamil and from $-0.15$ to $+0.24$ in Thai.}
\label{tab:ordering}
\end{table}

Tamil letters rise from 35.34\% to 89.34\% of all output letters. The two systems also write different amounts of text. Both properties survive shuffling, so a gap can remain even when almost all phrases have been broken up. The diagnostic cannot apportion the original gain among script, length and order. Scoring grapheme clusters as units gives a reduction of 15.24 points in Tamil and 8.84 in Thai. On whitespace-delimited Tamil words, the rate falls from 98.84\% to 94.56\%.

\paragraph{Do correct phrases occur near the right audio?}
We next look for exact strings of 16 characters after removing spaces. We use strings that occur once in the reference of a file and lie within a single annotated turn. For each match, the ninth character locates a predicted segment. We count a reference string once if any such segment overlaps the turn. Segment times come from Whisper.

In Thai the match rate rises from 29.50\% with F to 35.47\% with G. In Tamil it rises from 0.04\% to 0.61\%. Requiring the segment midpoint to lie within two seconds of the reference interval gives similar changes of 5.94 and 0.57 points. Circularly shifting those midpoints by half a recording gives 0.03\% for both systems in Thai and zero in Tamil. The test rewards exact local text and can miss a correct word with an alternative spelling.

\paragraph{Locating the first different action.}
For a window with a fixed list of attempts, ask two questions at each step. Does the decoder draw another candidate? If it stops, which candidate does it keep? As long as both answers match, the same induction as in Proposition~\ref{prop:path} applies. The eligible sets at exhaustion can differ while their highest-confidence member stays the same.

This gives a test that takes just the earlier run as input. Replay the second check on its candidates in order. Stop when the number of draws first differs or the two checks select different candidates after the last draw. In the first case the shorter prefix is already available. In the second case all six draws are available. Up to this point the answers require no candidate from the other run. Later text may still coincide.

We ran this diagnostic after observing individual examples. A separate program used only the D and F logs to record its predictions before comparing them with H and G. Across the 152 inputs and two prompt settings, the first different action was a shorter retry sequence in 196 pairs. In 103 pairs low confidence required another try despite a flag disagreement, and the first action to change was which of six attempts to keep. In the remaining five pairs the recorded paths agreed.

The attempt counts confirmed all 196 stopping changes. For the 103 selection changes the emitted segment metadata identified both choices uniquely. All 17 earlier six-attempt windows on the common prefixes also had uniquely identifiable choices. In two of the 196 pairs the final text still matched exactly. A change in action therefore need not change the words.

\paragraph{How can fewer attempts per window cost more overall?}
In the 30-minute far-field Tamil conversation from the introduction, F and G generate the same six candidates on the first window. Both reject every candidate at first. Candidate five scores 3.26 on bytes and 1.82 on ranks with halves. Its average log probability is $-1.25$, below the $-1$ cutoff. Candidate six passes both compression checks but has still lower confidence ($-4.67$).

When attempts run out, F can choose only candidate six from the pool that passed its compression check. G can also choose candidate five and prefers it. The next window starts at 28.86\,s under F and 9.44\,s under G. Average attempts per window fall from 5.85 to 5.16, while the number of windows grows from 66 to 112. Total attempts thus rise from 386 to 578. This example was chosen for the large increase in work.

\begin{table*}[t]
\centering\tabstart
\begin{tabular}{@{}llrrrrrr@{}}
\toprule
 & & Mean CER (\%) & Windows & Confidence & Compression & Total attempts & Per window\\
\midrule
Tamil & D & 84.74 & 1,435 & 1,341 & 5,445 & 8,221 & 5.73\\
 & F & 84.82 & 1,434 & 1,343 & 5,466 & 8,243 & 5.75\\
 & G & 64.41 & 2,158 & 1,213 & 5,445 & 8,816 & 4.09\\
 & H & 66.25 & 2,101 & 1,182 & 5,555 & 8,838 & 4.21\\
\midrule
Thai & D & 28.57 & 367 & 4 & 967 & 1,338 & 3.65\\
 & F & 28.66 & 353 & 5 & 958 & 1,316 & 3.73\\
 & G & 20.55 & 367 & 7 & 7 & 381 & 1.04\\
 & H & 21.85 & 392 & 10 & 38 & 440 & 1.12\\
\bottomrule
\end{tabular}
\caption{Every window starts with one attempt. We count an additional attempt under confidence whenever low confidence alone requires it. The remaining retries are attributed to compression. These three columns sum to total attempts. The final column divides total attempts by windows.}
\label{tab:transfercost}
\end{table*}

Table~\ref{tab:transfercost} separates the number of windows from retries. Among 93 Tamil files, 42 first differ in the number of attempts made on a window. Across these files G saves 417 attempts relative to F. The other 51 first differ in the choice after six attempts. G uses 990 more attempts across those files. In total, G saves 151 retries but starts 724 more windows. The net increase is 573 attempts. In Thai, G saves 949 retries and starts 14 more windows. None of these counts measures elapsed time.

A Thai loss with the prompt on illustrates the other direction of the selection effect. The speaker has finished a phrase about the problems that arise. Only 0.484\,s of the file remains. Both D and H take six attempts on this final window. D selects the fifth and H the fourth. Each system uses ten attempts on the full recording, but the change adds 102 character errors, all insertions on the recorded alignment. The extra output begins in a segment whose timestamp starts before the end of the audio. A filter based on that endpoint alone would miss part of the problem.

\paragraph{What a correct phrase can miss.}
An example from a different Tamil conversation begins with greetings. One speaker then asks whether the other has eaten. G keeps words about eating but repeats the question form where the reference gives an answer. In a Thai example the speaker actually repeats a phrase meaning \emph{cannot do it}. Both outputs retain repetitions yet lose part of the explanation about lack of money. These excerpts illustrate why counting correct characters and deciding whether a conversation was faithfully conveyed are different tasks.

\subsection{Other implementations}
We check how the intervention transfers to libraries with different rules for handling repeated text. We keep them separate from Table~\ref{tab:main}. For the clean long-form comparison, Transformers used three ten-file inputs per language and the other two libraries used one longer concatenation.

\paragraph{Transformers.}
The comparison enables a recommended two-byte token threshold of 1.35 with prior text disabled. Compression fallback is optional. Replacing the check lowers mean CER by 9.20 points across 17 languages. In the screened eight-language subset the mean reduction is 14.02 points. The implementation and candidate representation differ from the byte test in Section~\ref{sec:mechanism}.

A request to retry at the last temperature creates no additional attempt. Counting actual attempts on clean and stress speech in the screened group gives 3,574 retries across 1,029 windows for the token check and 86 across 1,037 windows for the rank check. The fractions of windows with at least one retry are 73.28\% and 4.53\%. Dividing requests by attempts would answer a different question.

\paragraph{whisper.cpp.}
On clean speech, replacing the entropy test and disabling the prompt raises mean CER by 2.79 points in the screened subset. With both prompts off, the gap is 1.47 points there and 0.73 across all 17 languages. C++ and Python differed on two of 14,251 scores, both on Punjabi stress audio. Replacing a partial character once instead of twice left both scores above 2.4.

\paragraph{WhisperKit.}
In the screened subset, the pattern setting lowers CER by 8.40 points against the default and 0.24 against disabled compression. The seed streams overlap. For adjacent seeds all 8,191 draws agree after a one-step shift, so the three seeds do not provide independent replications.

\section{When the bottleneck is output length}
\label{app:capacity}

\subsection{A bound on possible matches}
A compression rule cannot make a fixed decoder window accommodate arbitrary text. For the \fw{} backend used here, CTranslate2 limits the number of generation steps to the smaller of half the total length and the remaining context \citep{ct2}. With a total length of 448 and starting position $p$, this is $\min(224,448-p)$. Timestamps and control tokens consume steps. One retry supplies a replacement candidate. A new window can contribute additional text.

Two tempting tests of capacity are insufficient. The usual tokenization of a string need not be its shortest tokenization. Even its shortest exact byte representation can be longer than one that gives zero error after scoring normalization. In 299 short inputs, 132 raw references require more than 224 ordinary tokens on an exact byte-cover calculation. Four of these fit when the reference is normalized first.

We therefore bound the score directly. Assign nonnegative integer weights to canonical decomposition components of a chosen script. Let $W$ sum the weights and require that the scoring normalization cannot increase them. Unrelated symbols, replacements for invalid bytes and automatic spaces have weight zero. We verify the conditions for the Unicode version, script and normalization in use. They need to be checked again for a different scorer.

Track the unfinished \utf{} prefix $q$ while reading the bytes of an ordinary vocabulary token. A transition to $q'$ produces weight $g$ from completed code points. This handles characters split across tokens. Suppose a nonnegative integer potential $\phi$, zero at the empty prefix, and constant $C$ satisfy
\begin{equation}
g+\phi(q')-\phi(q)\le C
\label{eq:potential}
\end{equation}
for every applicable state and token. Summing cancels interior terms, so at most $K$ ordinary tokens can emit weight at most $KC$. Dropping a final unfinished state preserves the bound since its potential is nonnegative. This also permits a reset at a segment boundary, provided no weighted symbol is injected.

Let $M$ be the largest weight of a single code point of the normalized reference $r$. An insertion cannot reduce weight. A deletion or substitution reduces it by at most $M$. For $M>0$, the number of errors $e$ satisfies
\begin{equation}
e\ \ge\ \max\left(0,\left\lceil
        \frac{W(r)-KC}{M}\right\rceil\right).
\label{eq:editbound}
\end{equation}
For $M=0$ we use zero. We use an optimizer only to suggest integer weights and check the transition inequalities separately. A reference may contain several scripts. We require zero weights outside the tracked script and validate the allowed prefix states before accepting a certificate.

\subsection{A file can have several windows}
Among 186 short inputs in the ten selected languages, 115 have a positive lower bound under a one-generation budget. The pooled minimum is 7,014 errors per 39,544 characters. This is a hypothetical character-weighted lower bound. It would be incorrect to apply it to one API call. Of the 299 inputs, 296 last at most 28 seconds. Even among these short inputs, greedy \ow{} and zero-temperature \fw{} use multiple internal windows on 83 and 75 inputs, respectively. All 15 and 13 apparent violations of the single-generation bound fall in these groups.

For the boundary comparison in Section~\ref{sec:deployment}, we concatenate the six input waveforms including their 0.3-second tails to verify equality with the clean waveform. We then submit the six pieces independently under D and G. This changes acoustic context, prompt state, timing and sampling opportunities. We join the recognized strings in file order for CER.

The fourth B1 Kannada source has 190 reference characters. A single attempt would require at least 46 edits. D makes 13 and G makes 15. The recorded segment temperatures and lengths require two windows in each run. Across the 240 file and system pairs in the ten-language scope, 38 have a strictly positive bound after accounting for compatible decoder paths. None violates it. The other 168 pairs are still included in the observed scores.

\subsection{Does output capacity predict which check to use?}
We also explored choosing the decoding policy by language. We compute the development text token count divided by its recorded duration. This combines speaking rate, pauses and tokenization. It is not a measure of intrinsic language difficulty.

For rates up to eight tokens per second, the proposed rule uses D. Between eight and $448/30$ it uses G. Above this level, it cuts the waveform at low-energy points and applies G separately to each piece. The cut objective targets about 176 expected tokens per piece, smoothing 10\,ms energy frames over 16 positions. Every sample enters exactly one piece. After decoding we suppress outputs for pieces on which the local voice activity detector finds no speech \citep{silero2021,fasterwhisper}. The extra detection and segmentation are absent from G.

This design used B0 and B1. On the reserved B2 comparison it improves the mean over G by 1.41 points while six languages improve, five tie and six worsen. All six losses exceed two points. Leaving out one language at a time moves the mean difference from $-3.02$ to $+0.44$. This alternative fails the intended protection against concentrated harm.

Two observations help explain the result. A clean B1 Malayalam input with 853 reference characters gives G four internal windows. To bound the number of matches, sort the reference characters by increasing weight. Even the lightest 554 together exceed the four-window budget $4\cdot224C$. At most 553 can match, so at least 300 edits are necessary. G makes 529. Segmentation gives ten windows and 273 errors before any suppression. The original budget precludes this score. It cannot account for the entire improvement.

On a B0 Kannada stress input, the local detector drops the final piece, which overlaps 0.71 seconds of the last source file. A separate whole-waveform detector identifies 0.246 seconds of speech inside this overlap. Suppressing the 16 output characters reduces edit distance from 206 to 194. In a further check on 60 new source files in the five highest-rate languages, the suppressed regions still overlap original audio. Overlap alone cannot establish lost speech, but it rules out the intended guarantee of discarding only artificial gaps.

\begin{table*}[t]
\centering\tabstart
\begin{tabular}{@{}lrrrrrrrrr@{}}
\toprule
 & \multicolumn{3}{c}{Child elapsed time (s)} & \multicolumn{3}{c}{Host CPU time (s)} & \multicolumn{3}{c}{Errors / deletions}\\
\cmidrule(lr){2-4}\cmidrule(lr){5-7}\cmidrule(l){8-10}
Setup & D & F & G & D & F & G & D & F & G\\
\midrule
CPU \fw{} & 2,839 & 2,579 & 1,830 & 2,734 & 2,439 & 1,666 & 1,679/796 & 1,439/932 & 781/499\\
CPU \ow{} & 6,003 & 4,566 & 2,675 & 9,170 & 6,769 & 3,596 & 1,217/879 & 1,284/1,054 & 863/548\\
T4 \fw{} & 118.95 & 109.06 & 90.38 & 61.53 & 51.57 & 35.70 & 1,227/817 & 1,636/1,239 & 769/492\\
T4 \ow{} & 271.07 & 257.71 & 204.74 & 121.48 & 107.24 & 54.83 & 1,750/1,041 & 1,697/1,121 & 867/557\\
\bottomrule
\end{tabular}
\caption{Same selected clean inputs as Table~\ref{tab:cost}. Times include both orders. Host CPU time covers transcription and can exceed elapsed time with multiple threads. Error counts include each recording once, using one optimal alignment for deletions.}
\label{tab:child}
\end{table*}

\section{Resource measurements}
\label{app:cost}

\subsection{Matched costs}
The model, tokenizer and device stay fixed within a comparison. We use the sequential Python interfaces of openai-whisper 20250625 and faster-whisper 1.2.1 with Turbo. The CPU measurements used separate Colab machines for the two libraries. The GPU measurements used the same Tesla T4 for both. In \ow{} the fp16 option affects decoding, and we retain the library's model loading behavior.

For each call, start a new process, load the model, warm up on three seconds of silence with English selected, then reset the seed to zero. We use two host threads. Start with an in-memory waveform. Time the call through the last segment, consuming the full iterator for \fw{}. We synchronize CUDA at the timing boundaries. No other timing child runs concurrently in the same environment. File caching can persist. End-to-end child time also includes startup, loading, warm-up, scoring and saving the result.

We run each order and its reverse. On the T4, we measure \fw{} forward, \ow{} forward, \ow{} reverse and \fw{} reverse. The 72 calls behind Table~\ref{tab:cost} comprise three recordings, three configurations, two orders and four setups. An additional Korean stress recording and a constructed repeated English input give 24 more \fw{} calls across the CPU and T4. We match outputs across the two orders. All 48 pairs agree on transcript, segmentation and errors.

\paragraph{Text processing alone.}
We also isolate the G score on 6,349 recorded first attempts from D. In four order-controlled CPU comparisons the median of the mean per-call thread times is 222, 131 and 147 microseconds for \ow{} Turbo, \fw{} Turbo and \ow{} large-v3 texts. Input length and content vary across these sets. These are times for the whole replacement statistic. The original also runs a compression, so these values do not measure its incremental cost or the time spent decoding.

\paragraph{Startup and memory.}
Including startup reduces the measured T4 savings against D to 24.02\% for \fw{} and 24.47\% for \ow{} (Table~\ref{tab:child}). Host memory is the high-water resident set of the process including loading. On T4, host peaks for D, F and G are 2,263, 2,262 and 2,263\,MiB in \fw{} and 4,007, 4,007 and 4,008\,MiB in \ow{}. Table~\ref{tab:cost} reports sampled total device memory used via NVML, including about 447\,MiB of initial usage. The longest sampling gaps per call range from about 57 to 94\,ms. Shorter peaks could go unseen. The 32\,MiB increase over D occurs on Bengali in the reverse \fw{} order.

\paragraph{Sensitivity to the workload.}
In CPU \fw{}, the Bengali G call is 0.31\% faster in one order and 0.26\% slower in the other than F. Across the five \fw{} CPU inputs and both orders, the largest increases for G over F are 2.92\% for wall time, 2.79\% for CPU time and 0.40\% for peak host memory. Requiring all three costs to stay within 1\% on both orders and neither errors nor deletions to rise admits three of five inputs against F and two against D. These are illustrative tolerances.

The additional English input plays the first three source files twice. On CPU \fw{}, both F and G make 27 errors with 12 deletions and D makes 30 errors with 14 deletions. In T4 \fw{} on Korean stress audio, D makes 121 errors and G makes 23, while deletions increase from eight to ten. Shorter outputs can be more costly to a user even if the total edit count falls.

On a separate development sample, we take the median of three durations per language and setting. Across 12 languages the median saving over F is 0.13\% in \ow{} and 0.08\% in \fw{}. Summing the per-language medians gives savings of 42.00\% and 36.72\%. Some \fw{} repeats yielded different transcripts. We exclude these observations and concurrent job durations from the matched timing tables.

\paragraph{Validation of T4 calls.}
We retain 48 complete calls. One F call failed a combined language and queue check after timing and lacks a complete record. Its cause is unknown. The first D call passed that check. The other 47 calls used separate checks with up to one second for the queue to drain after timing. Three of the 29 subsequent \fw{} calls had pending work that cleared within 1.2\,ms.

We checked the raw timing events for all 96 complete calls using each library's own timestamps. The measurements exclude network transfers and billing. The replacement requires no training.

\section{Data and use}
\label{app:data}
We use \fleurs{} (Google, revision starting \texttt{70bb2e84}) and IndicVoices, both distributed under CC BY 4.0, and the \flores{} devtest references under CC BY-SA 4.0. For the additional English checks we use the transcripts supplied with the respective corpora. The Rev16 and Earnings licenses cover transcripts and associated alignment text under CC BY-SA 4.0. Rights to underlying recordings are separate. TED-LIUM 3 is distributed under CC BY-NC-ND 3.0. For the targeted follow-up we use Indic DiarBench under CC BY 4.0 and TVSpeech under the CC BY terms in its data card. The accompanying figures contain aggregates and a constructed text example. The analysis package contains no speech or individual transcripts.